\documentclass[pdflatex,sn-mathphys]{sn-jnl}

\jyear{2021}%

\theoremstyle{thmstyleone}%
\usepackage{booktabs} 
\usepackage{arydshln}

\theoremstyle{thmstyletwo}%

\theoremstyle{thmstylethree}%

\usepackage{amsmath,amssymb} 
\usepackage{cleveref}
\usepackage{color}
\usepackage{multirow}
\usepackage{graphicx}
\usepackage{comment}
\usepackage{changepage}
\usepackage{wrapfig}
\usepackage{colortbl} 
\usepackage{arydshln} 
\usepackage{amsthm}
\usepackage{bm}
\usepackage{rotating}
\usepackage{makecell}

\definecolor{darkgreen}{RGB}{5,102,8}

\newif\ifshowextra
\showextratrue

\newcommand{\figorbox}[1]{%
  \IfFileExists{#1}{\includegraphics[width=\linewidth,height=0.72\textheight,keepaspectratio]{#1}}{%
    \fbox{\parbox[c][5cm][c]{0.9\linewidth}{\centering Placeholder for \texttt{\detokenize{#1}}}}}}

\ifdefined\normalbaroutside\normalbaroutside\fi

\makeatletter
\let\ps@titlepage\ps@plain
\def\ps@headings{%
  \let\@mkboth\markboth
  \let\@oddfoot\@empty\let\@evenfoot\@empty
  \def\@evenhead{\normalfont\thepage\qquad\rightmark\hfil}%
  \def\@oddhead{\normalfont\hfil\leftmark\qquad\thepage}%
}
\def\toclevel@paragraph{2}
\makeatother
\begin{document}


\title[OmniCardio]{A scalable autoregressive foundation model for versatile cardiovascular signal generation}


\author[1,2]{Zheyu Wang}\email{welda.z.wang@gmail.com}
\equalcont{These authors contributed equally to this work.}

\author*[1,2]{Yuyang Miao}\email{ym520@ic.ac.uk}
\equalcont{These authors contributed equally to this work.}

\author[1]{Haoran Chen}\email{2982821034@qq.com}

\author[3]{Luyun Fan}\email{katevan@163.com}

\author[4]{Danilo P. Mandic}\email{d.mandic@imperial.ac.uk}

\author*[1,2]{Liyuan Wang}\email{liyuanwang@tsinghua.edu.cn}

\affil[1]{Department of Psychological and Cognitive Sciences, Tsinghua University, Beijing, China}
\affil[2]{IDG/McGovern Institute for Brain Research, Tsinghua University, Beijing, China}
\affil[3]{Beijing Anzhen Hospital of Capital Medical University, Beijing Institute of Heart Lung and Blood Vessel Diseases, Chinese Institutes for Medical Research, Beijing, China}
\affil[4]{Department of Electrical and Electronic Engineering, Imperial College London, London, United Kingdom}

\abstract{
Cardiovascular diseases account for nearly one in three deaths worldwide. Continuous monitoring of cardiac electrical activity and haemodynamics supports early detection and diagnosis. However, artefacts and interruptions compromise signal quality, while simultaneous recordings often require specialized sensors. Here we introduce OmniCardio, an autoregressive foundation model for multimodal cardiovascular signal generation. OmniCardio learns how photoplethysmography (PPG), electrocardiography (ECG) and arterial blood pressure (ABP) evolve together within and across heartbeats, enabling any-to-any generation spanning signal restoration and cross-modal translation. We scale pretraining from 295 to 8,424 hours through parallel next-token prediction over compressed waveforms, with larger models yielding greater gains in waveform fidelity as less of the target signal is observed. Post-training extends generation in space by reconstructing twelve-lead ECG from a single lead and in time by continuing waveforms within and across modalities. OmniCardio substantially outperforms leading specialist models and its diffusion-based counterpart in imputation and translation, while accelerating batched inference up to 79-fold. In independent clinical and wearable cohorts, generated waveforms markedly improve vital sign estimation, short-term forecasting and detection of cardiovascular abnormalities. These results establish autoregression as a scalable foundation for comprehensive cardiovascular monitoring from limited and imperfect measurements.
}



\maketitle

\section{Introduction}\label{sec1}

\begin{figure}[!t]
\centering
\figorbox{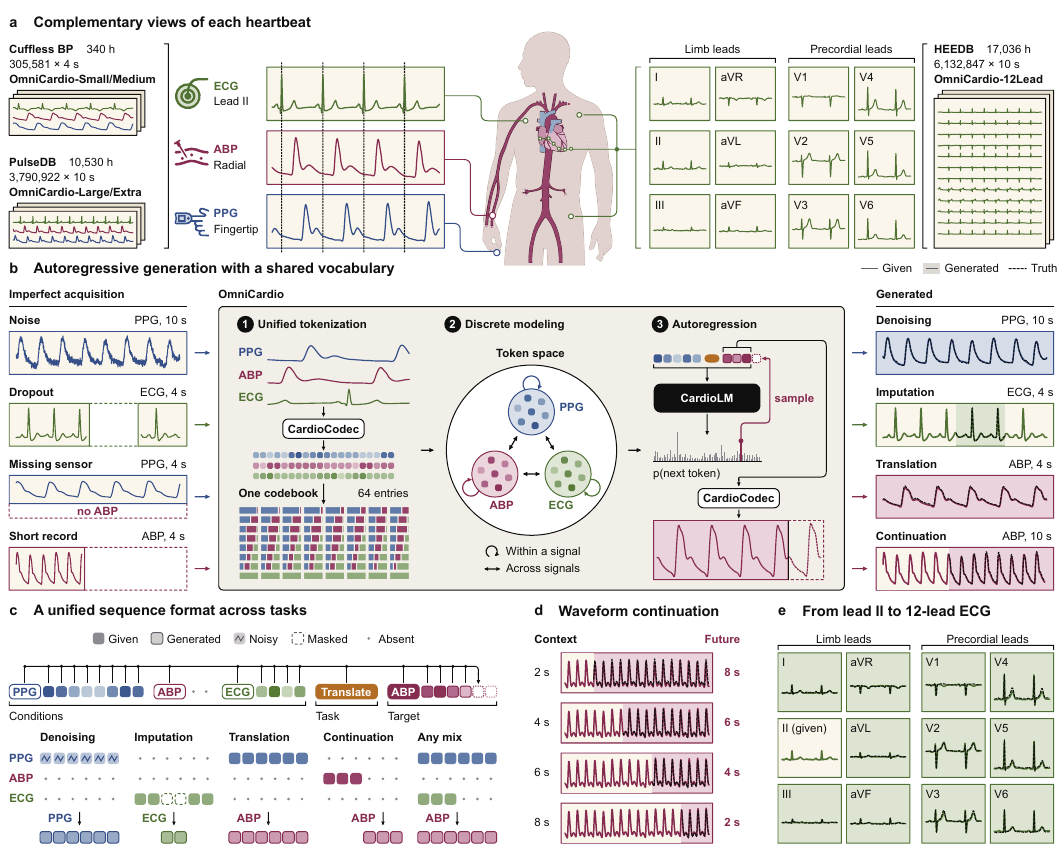}
\caption{\textbf{A scalable autoregressive framework for multimodal cardiovascular signal generation.}
\textbf{a}, The photoplethysmogram (PPG), electrocardiogram (ECG) and arterial blood pressure (ABP) provide complementary views of each heartbeat. Recording durations shown for Cuffless BP~\cite{kachuee2015cuffless}, PulseDB~\cite{wang2023pulsedb} and HEEDB~\cite{koscova2026heedb} include the training, validation and test sets.
\textbf{b}, CardioCodec represents all modalities using a shared vocabulary of 64 signal tokens. CardioLM models their temporal and cross-modal dependencies through next-token prediction.
\textbf{c}, A unified sequence format specifies the input signals, task construction and target modality across a variety of generation settings in signal restoration and cross-modal translation.
\textbf{d}, OmniCardio-Extra generates the remainder of a 10-s ABP waveform from the first 2--8~s.
\textbf{e}, OmniCardio-12Lead reconstructs a standard 12-lead ECG from lead II alone.
}
\label{fig:overview}
\end{figure}

Cardiovascular diseases remain the leading cause of death worldwide, claiming an estimated 20 million lives annually~\cite{who2025cvd}. Intermittent clinical assessments can miss transient or asymptomatic disturbances in cardiac rhythm and haemodynamics, delaying intervention~\cite{quer2020screening,wijnberge2022monitoring}. Atrial fibrillation (AF), for example, may remain undiagnosed until after a stroke~\cite{sposato2015diagnosis}, while hypotension can escape detection between cuff readings~\cite{wijnberge2022monitoring}. Continuous monitoring helps detect these abnormalities, yet no single signal captures the full sequence of electrical and haemodynamic events within each heartbeat (Fig.~\ref{fig:overview}a). Electrocardiography (ECG) records the electrical activation that triggers cardiac contraction. Ventricular ejection generates an arterial blood pressure (ABP) pulse, and photoplethysmography (PPG) tracks the accompanying changes in peripheral blood volume~\cite{charlton2022hemodynamics}. Acquiring these complementary signals entails a trade-off between reliability and accessibility. Wrist PPG is readily available but susceptible to motion artefacts and poor sensor contact~\cite{charlton2022wearable,varma2024promises}. Prolonged single-lead ECG often uses an adhesive patch, twelve-lead ECG requires chest and limb electrodes~\cite{steinberg2017ambulatory}, and reference ABP monitoring involves arterial catheterization~\cite{saugel2020pressure}. Even with high-quality recordings, timely intervention may also require anticipating cardiovascular changes over subsequent heartbeats~\cite{wijnberge2020effect,cha2024machine}.

Multimodal generation is promising to address these challenges by exploiting the physiological coupling among cardiovascular signals (Fig.~\ref{fig:overview}b). A generative model can restore noisy or incomplete recordings and synthesize signals that are difficult to acquire. In both cases, complementary observations of the same heartbeats can improve waveform fidelity~\cite{chen2026unicardio}. Most physiological foundation models, however, learn transferable representations for discriminative tasks such as arrhythmia detection and cardiovascular risk prediction~\cite{han2026review,gu2026cardiac}. These representations struggle to faithfully reproduce detailed waveform morphology and timing in generation. Existing generative methods typically learn individual tasks such as PPG and ECG imputation~\cite{xu2022pulseimpute}, or specific modality pairs such as PPG-to-ECG and PPG-to-ABP translation~\cite{ibtehaz2022ppg2abp,ding2026ppg}. We previously introduced UniCardio~\cite{chen2026unicardio}, the first diffusion model to unify denoising, imputation and translation across PPG, ECG and ABP. Pretrained on just 295 hours of recordings, this compact model achieved modest gains over specialist models yet proved difficult to scale to larger datasets and longer recordings.

Diffusion and autoregression, two dominant paradigms of large-scale generative modelling~\cite{peebles2023scalable,brown2020language,tian2024visual,borsos2023audiolm}, differ fundamentally in how waveform generation relates to physical time. Conventional diffusion models iteratively refine an entire signal window~\cite{kong2021diffwave,chen2026unicardio}. Autoregressive models extend the waveform with each prediction, following the temporal order of physiological events. We hypothesized that a single next-token prediction objective could capture both physiological coupling among signals within each heartbeat and temporal dependencies across successive beats. Within the observed interval, these relationships help recover what a sensor missed and infer what another would have recorded. Once observations cease, they guide waveform continuation within and across modalities. Autoregressive transformers also improve computational efficiency by processing all target positions in parallel during training~\cite{vaswani2017attention} and reusing previous computations during inference~\cite{kwon2023efficient}. Scaling this approach requires compressing waveforms with distinct physical origins and measurement scales into short token sequences, while preserving detailed morphology and intermodal timing essential for physiological interpretation.

Here we introduce \textbf{OmniCardio}, an autoregressive foundation model for versatile multimodal cardiovascular signal generation (Fig.~\ref{fig:overview}b--e). Its neural codec combines modality-specific encoders and decoders with shared compression and residual vector quantization, which represent PPG, ECG and ABP using a shared vocabulary of just 64 signal tokens. Penalizing amplitude and slope errors helps preserve sharp electrical deflections and steep arterial upstrokes under five- to tenfold temporal compression. An autoregressive transformer models the joint dynamics of these signals on a shared time axis, using phase offsets to distinguish modalities. Bidirectional attention over observations and causal attention over the target enable a single pretrained model to support \textbf{33 generation settings} spanning signal restoration and cross-modal translation. We scale pretraining nearly \textbf{30-fold}, from 295 hours of four-second Cuffless BP recordings~\cite{kachuee2015cuffless} to 8,424 hours of ten-second PulseDB recordings~\cite{wang2023pulsedb}. With temporal compression and key-value caching, OmniCardio also achieves a \textbf{79-fold} speed-up in batched inference, highlighting its potential for real-time monitoring on wearable and other edge devices.

Increasing model capacity improves waveform fidelity across all generation settings, with greater gains as less of the target signal is observed. OmniCardio substantially outperforms leading specialist models and its diffusion-based counterpart in imputation and translation, and complementary signals at inference further reduce waveform errors. In independent cohorts, improved waveform fidelity translates into more accurate estimates of vital signs and more reliable detection of cardiovascular abnormalities. Generating ECG from wrist PPG reduces heart rate estimation error by 74.9\%, while restoring incomplete ECG raises AF detection accuracy from 62.8\% to 95.0\%. OmniCardio also reconstructs twelve-lead ECG from lead II alone, enabling improved diagnostic discrimination and direct interpretation by clinicians. Given just four seconds of ABP, waveform continuation enables OmniCardio to forecast mean arterial pressure over the next six seconds to within 1.27~mmHg on average. These results establish autoregression as a scalable foundation for comprehensive cardiovascular monitoring from limited and imperfect measurements.

\section{Results}\label{sec2}

\subsection{Scalable autoregressive modelling of cardiovascular signals}

\textbf{OmniCardio} supports comprehensive cardiovascular monitoring by restoring degraded recordings, synthesizing hard-to-acquire signals and extending waveforms beyond the observed interval (Fig.~\ref{fig:overview}a,b). These capabilities exploit physiological coupling within each heartbeat and temporal dependencies across successive beats. When an ABP recording contains a gap, for example, neighbouring pulses provide information about rhythm and waveform morphology, while ECG and PPG reveal the timing of ventricular activation and peripheral pulse arrival, respectively~\cite{charlton2022hemodynamics}. If ABP is entirely unavailable, OmniCardio can generate the pressure waveform from PPG, ECG or both. Once observations cease, the preceding waveforms provide context for generating subsequent pulses. We unify these tasks through conditional next-token prediction (Fig.~\ref{fig:overview}c). A single pretrained model supports 12 denoising, 12 imputation and 9 cross-modal translation settings. Post-training extends generation \textbf{in space} through twelve-lead ECG reconstruction from lead II alone, and \textbf{in time} through waveform continuation within and across modalities (Fig.~\ref{fig:overview}d,e).

\begin{figure}[p]
\centering
\figorbox{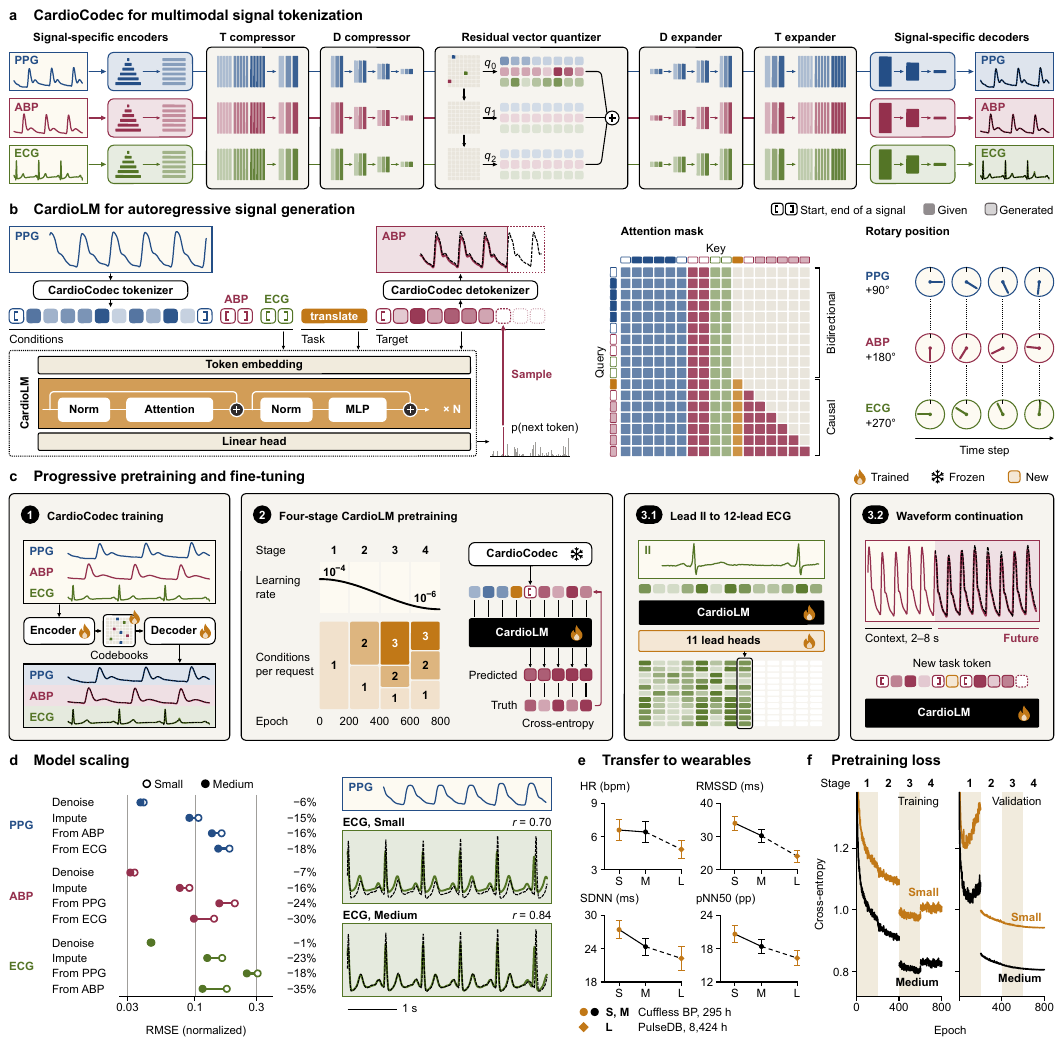}
\caption{\textbf{Architecture, training and scaling of OmniCardio.}
\textbf{a}, CardioCodec combines modality-specific encoders and decoders with shared compression and expansion along the temporal (T) and feature (D) dimensions, and a three-level residual vector quantizer ($q_0$--$q_2$). CardioLM uses only the first level ($q_0$).
\textbf{b}, CardioLM applies bidirectional attention to observed signals and causal attention to the target. Rotary position embeddings combine a shared time index with modality-specific phase offsets.
\textbf{c}, CardioCodec training, multi-stage CardioLM pretraining and post-training for twelve-lead ECG reconstruction and waveform continuation. The pretraining epoch scale applies to OmniCardio-Small and -Medium.
\textbf{d}, Left, Root mean squared error (RMSE) in normalized units across 12 single-input settings ($n=20{,}000$ Cuffless BP test segments per setting). Percentages indicate relative changes from OmniCardio-Small to -Medium. Right, ECG generated from the same PPG segment by the two models. $r$, Pearson correlation coefficient with the recorded ECG. For imputation, we score only the missing interval.
\textbf{e}, Mean absolute errors ($\pm$ s.e.m.) in heart rate (HR) and heart rate variability (HRV) estimated from ECG generated from wrist PPG, with chest ECG as the reference ($n=15$ participants in WESAD~\cite{schmidt2018wesad}). S, M and L denote the small, medium and large models, respectively. RMSSD, root mean square of successive differences between interbeat intervals. SDNN, standard deviation of normal-to-normal intervals. pNN50, percentage of successive interval pairs differing by more than 50~ms. Lower values are better.
\textbf{f}, Training and validation loss across multiple pretraining stages.
}
\label{fig:method}
\end{figure}

To reduce the number of autoregressive steps while preserving the fine structure of individual heartbeats, we develop a neural codec, \textbf{CardioCodec} (Fig.~\ref{fig:method}a). Modality-specific encoders extract features at multiple temporal scales, and a shared network reduces temporal resolution and feature dimensionality. A residual vector quantizer~\cite{zeghidour2022soundstream} encodes each compressed frame at three successive levels. During training, we penalize reconstruction errors in amplitude and local slope to preserve sharp electrical deflections and steep arterial pulse upstrokes. For autoregressive modelling, we use only the first quantization level, which assigns each frame one of just 64 signal tokens shared by PPG, ECG and ABP. Even at this level, mean Pearson's $r$ between reconstructed and recorded waveforms exceeds 0.99 for PPG and ABP and 0.97 for ECG, including in cross-dataset evaluations (Supplementary Fig.~\ref{fig:appx-codec}). At 125~Hz, fivefold and tenfold temporal compression map four- and ten-second waveforms to 100 and 125 tokens, respectively. A 2.5-fold increase in waveform duration thus requires only 25\% more autoregressive steps.

We freeze CardioCodec and pretrain \textbf{CardioLM}, an autoregressive transformer that organizes the available signals, generation task and target modality into a single token sequence (Fig.~\ref{fig:method}b,c). To preserve physiological timing, we adapt rotary position embeddings~\cite{su2024roformer} so that tokens representing the same interval share a time index, while phase offsets distinguish modalities. This shared time axis allows CardioLM to capture the delay between an ECG R peak and the ensuing peripheral pulse even though all PPG tokens precede the ECG tokens. Through bidirectional attention over observations and causal attention over the target~\cite{dong2019unified}, each prediction draws on all aligned observations, including those on both sides of a gap, and preceding target tokens. During pretraining, teacher forcing~\cite{williams1989learning} supplies these tokens from the reference waveform, enabling parallel computation of next-token prediction losses~\cite{vaswani2017attention}. Following our continual learning paradigm~\cite{chen2026unicardio}, we progressively apply this objective to generation settings with one, two and three input modalities, sampling all three groups equally in the final stage.

Scaling OmniCardio improves waveform fidelity and supports transfer from intensive care to wearable monitoring (Fig.~\ref{fig:method}d--f). OmniCardio-Small, -Medium and -Large have 6.03, 22.14 and 37.90 million transformer parameters, respectively (Supplementary Table~\ref{tab:training-setup}). Pretrained on 295 hours of four-second Cuffless BP recordings~\cite{kachuee2015cuffless}, OmniCardio-Medium achieves lower training and validation losses than -Small at every stage (Fig.~\ref{fig:method}f) and lower root mean squared error (RMSE) in all 33 generation settings. Relative RMSE reductions average 13.5\% overall, rising from 7.2\% for denoising to 12.0\% for imputation and 23.9\% for cross-modal translation (Supplementary Tables~\ref{tab:cuffless4s-1-cond}--\ref{tab:cuffless4s-3-cond}). For OmniCardio-Large, we scale pretraining nearly 30-fold to 8,424 hours of ten-second PulseDB recordings~\cite{wang2023pulsedb}. On WESAD~\cite{schmidt2018wesad}, ECG generated from wrist PPG without fine-tuning yields progressively more accurate estimates of heart rate (HR) and heart rate variability (HRV) as model size increases (Fig.~\ref{fig:method}e). From OmniCardio-Small to -Large, mean absolute error (MAE) falls by 26\% for HR, 19\% for the standard deviation of normal-to-normal intervals (SDNN), 29\% for the root mean square of successive differences (RMSSD) and 21\% for the percentage of successive interval pairs differing by more than 50~ms (pNN50).

\begin{figure}[!t]
\centering
\figorbox{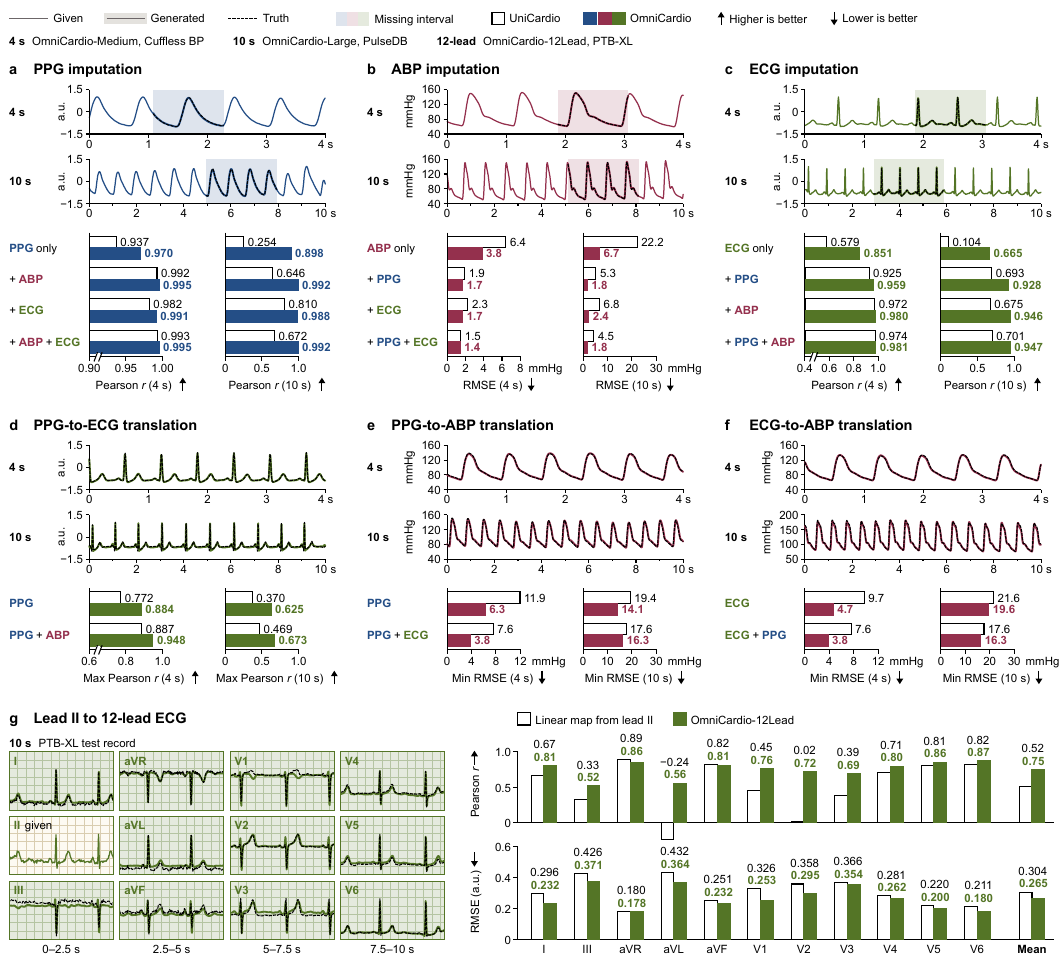}
\caption{\textbf{High-fidelity imputation, cross-modal translation and twelve-lead ECG reconstruction.}
\textbf{a--c}, Imputation from the incomplete signal alone or with additional modalities. All evaluation metrics are computed within the missing interval (shaded, 30\% of each segment).
\textbf{d--f}, Cross-modal translation from one or two input signals, evaluated over the full segment. Maximum $r$ for ECG and minimum RMSE for ABP are computed independently for each segment over time shifts of $\pm80$~ms.
In \textbf{a--f}, bars show means across 20,000 test segments per setting, with one waveform generated per segment by each model. UniCardio~\cite{chen2026unicardio} processes 10-s recordings in overlapping 4-s windows.
\textbf{g}, Twelve-lead ECG reconstruction from lead II on PTB-XL~\cite{wagner2020ptbxl}. Left, a representative 10-s recording displayed in four consecutive 2.5-s intervals. Right, mean Pearson's $r$ and RMSE for each generated lead and across all 11 generated leads, comparing lead-specific linear regression (open bars) with OmniCardio-12Lead (filled bars) ($n=2{,}158$ recordings from 1,877 patients). a.u., arbitrary units.
}
\label{fig:generation}
\end{figure}

\subsection{Versatile high-fidelity cardiovascular signal generation}

We evaluate OmniCardio-Medium on 20,000 four-second segments from Cuffless BP~\cite{kachuee2015cuffless} and compare it with OmniCardio-Large on 20,000 ten-second segments from PulseDB~\cite{wang2023pulsedb}. At a signal-to-noise ratio of 15~dB, mean Pearson's $r$ ranges from 0.986 to 0.998 across all 12 denoising settings on Cuffless BP (Supplementary Tables~\ref{tab:cuffless4s-1-cond}--\ref{tab:cuffless4s-3-cond}). On PulseDB, mean $r$ exceeds 0.96 for both models across all three modalities (Supplementary Figs.~\ref{fig:appx-generation}a and~\ref{fig:appx-medium-large-10s}). For imputation, OmniCardio closely reproduces peripheral pulse contours, arterial pressure upstrokes and ECG R peaks within gaps covering 30\% of each segment (Fig.~\ref{fig:generation}a--c and Supplementary Fig.~\ref{fig:appx-generation}b). Given the incomplete signal alone, OmniCardio-Large reduces RMSE by 62--74\% relative to -Medium on PulseDB. For ECG, mean $r$ rises from 0.107 to 0.665 and reaches 0.928 with additional PPG. With both complementary signals, mean $r$ exceeds 0.99 for PPG and 0.94 for ECG, and ABP RMSE falls below 2~mmHg on both datasets.

In cross-modal translation, OmniCardio infers beat timing and morphology entirely from other signals. For each segment, we determine maximum Pearson's $r$ and minimum RMSE and MAE independently over time shifts of $\pm80$~ms. For OmniCardio-Medium on Cuffless BP, adding ABP to PPG raises mean $r$ for ECG from 0.884 to 0.948, while adding ECG to PPG reduces ABP RMSE by 40\%. On PulseDB, OmniCardio-Large outperforms -Medium on every metric across all six translation settings (Supplementary Fig.~\ref{fig:appx-medium-large-10s}). With PPG alone, a common scenario in wearable monitoring, mean $r$ rises from 0.427 to 0.625 for ECG and from 0.897 to 0.972 for ABP. In the examples shown, generated ECG reproduces QRS timing and T-wave contours, while generated ABP captures dicrotic notches and beat-to-beat variations in pulse amplitude (Fig.~\ref{fig:generation}d--f and Supplementary Fig.~\ref{fig:appx-generation}c). The generated waveforms also enhance the interpretability of digital health assessments by allowing clinicians to directly inspect the physiological features underlying vital sign estimates and diagnostic predictions.

OmniCardio consistently outperforms its diffusion-based counterpart~\cite{chen2026unicardio} in imputation and translation, with larger gains on PulseDB across all 12 imputation settings (Fig.~\ref{fig:generation}a--f). With identical pretraining data and evaluation protocols, OmniCardio-Small surpasses the similarly sized UniCardio on every metric. Scaling to OmniCardio-Medium increases the mean relative reduction in RMSE from 10.4\% to 27.5\% (Table~\ref{tab:cuffless4s-four-task}). Averaging independently generated waveforms further reduces RMSE across all tasks (Supplementary Table~\ref{tab:efficiency}b--d). These gains in fidelity accompany considerable improvements in computation efficiency. OmniCardio-Small achieves 7.4 times the pretraining throughput of UniCardio (Supplementary Table~\ref{tab:efficiency}a). In batched inference, OmniCardio-Medium and -Large achieve 55-fold and 79-fold speed-ups, respectively, each generating 50 waveforms in less time than UniCardio takes to generate one. For OmniCardio-Large, this takes just 671~ms per ten-second recording on a single GPU, highlighting its potential for real-time wearable monitoring.

\begin{table*}[!t]
\centering
\caption{\textbf{Waveform imputation and cross-modal translation on Cuffless BP.}
We evaluate all methods on the same 20,000 paired 4-s test segments sampled at 125~Hz. We score imputation within the missing interval (30\% of each segment) and translation over the full segment. The input suffix -I denotes an incomplete signal. The model suffixes -F and -M denote task-specific fine-tuning and multimodal conditioning without further training, respectively. For UniCardio and OmniCardio, we average 50 independently generated waveforms pointwise before evaluation. For PPG-to-ECG translation, we filter both generated and recorded ECG at 0.5--40~Hz. Root mean squared error (RMSE), mean absolute error (MAE) and Pearson's $r$ are computed at zero lag. Min RMSE, Min MAE and Max $r$ are determined independently for each segment over time shifts of $\pm80$~ms. All values are means across segments. Amplitude errors are in normalized units for PPG and ECG and in mmHg for ABP. Bold indicates the best result for each metric across all methods and input combinations within each task.
}
\label{tab:cuffless4s-four-task}
\setlength{\tabcolsep}{3.5pt}
\renewcommand{\arraystretch}{1.25}
\resizebox{\linewidth}{!}{%
\begin{tabular}{@{}clc*{6}{w{c}{5.9em}}@{}}
\toprule
Task & Method & Input signals
& RMSE $\downarrow$ & Min RMSE $\downarrow$
& MAE $\downarrow$ & Min MAE $\downarrow$
& Pearson's $r$ $\uparrow$ & Max $r$ $\uparrow$ \\
\midrule

\multirow{8}{*}{\shortstack{PPG\\imputation}}
& PulseImpute~\cite{xu2022pulseimpute} & PPG-I
& 0.0747 & 0.0622 & 0.0553 & 0.0477 & 0.9843 & 0.9901 \\
& DeepMVI~\cite{bansal2021missing} & PPG-I
& 0.1615 & 0.1396 & 0.1201 & 0.1041 & 0.9592 & 0.9727 \\
& UniCardio~\cite{chen2026unicardio} & PPG-I
& 0.1076 & 0.0837 & 0.0772 & 0.0629 & 0.9653 & 0.9799 \\
\cdashline{2-9}[2pt/2pt]
& OmniCardio-Small & PPG-I
& 0.0940 & 0.0698 & 0.0698 & 0.0539 & 0.9721 & 0.9854 \\
& OmniCardio-Medium & PPG-I
& 0.0785 & 0.0615 & 0.0585 & 0.0474 & 0.9802 & 0.9888 \\
& OmniCardio-Medium-F & PPG-I
& 0.0668 & 0.0540 & 0.0499 & 0.0418 & 0.9858 & 0.9915 \\
& OmniCardio-Small-M & PPG-I, ABP, ECG
& 0.0484 & 0.0457 & 0.0383 & 0.0363 & 0.9949 & 0.9958 \\
& OmniCardio-Medium-M & PPG-I, ABP, ECG
& \textbf{0.0414} & \textbf{0.0393} & \textbf{0.0326}
& \textbf{0.0312} & \textbf{0.9961} & \textbf{0.9968} \\
\midrule

\multirow{8}{*}{\shortstack{ECG\\imputation}}
& PulseImpute~\cite{xu2022pulseimpute} & ECG-I
& 0.0851 & 0.0704 & 0.0455 & 0.0407 & 0.9212 & 0.9529 \\
& DeepMVI~\cite{bansal2021missing} & ECG-I
& 0.1706 & 0.1498 & 0.1013 & 0.0923 & 0.7760 & 0.8396 \\
& UniCardio~\cite{chen2026unicardio} & ECG-I
& 0.1713 & 0.1545 & 0.0828 & 0.0761 & 0.7705 & 0.8337 \\
\cdashline{2-9}[2pt/2pt]
& OmniCardio-Small & ECG-I
& 0.1403 & 0.1067 & 0.0673 & 0.0537 & 0.8205 & 0.9065 \\
& OmniCardio-Medium & ECG-I
& 0.1078 & 0.0835 & 0.0521 & 0.0430 & 0.8820 & 0.9368 \\
& OmniCardio-Medium-F & ECG-I
& 0.0898 & 0.0724 & 0.0442 & 0.0379 & 0.9121 & 0.9500 \\
& OmniCardio-Small-M & PPG, ABP, ECG-I
& 0.0483 & 0.0467 & 0.0284 & 0.0279 & 0.9804 & 0.9829 \\
& OmniCardio-Medium-M & PPG, ABP, ECG-I
& \textbf{0.0415} & \textbf{0.0407} & \textbf{0.0251}
& \textbf{0.0249} & \textbf{0.9851} & \textbf{0.9864} \\
\midrule

\multirow{8}{*}{\shortstack{PPG-to-ECG\\translation}}
& CardioGAN~\cite{sarkar2021cardiogan} & PPG
& 0.4493 & 0.3358 & 0.2767 & 0.2145 & 0.0020 & 0.3954 \\
& PPGFlowECG~\cite{fang2025ppgflowecg} & PPG
& 0.2113 & 0.1324 & 0.1063 & 0.0749 & 0.7199 & 0.8893 \\
& UniCardio~\cite{chen2026unicardio} & PPG
& 0.2413 & 0.1889 & 0.1402 & 0.1169 & 0.5925 & 0.7899 \\
\cdashline{2-9}[2pt/2pt]
& OmniCardio-Small & PPG
& 0.2331 & 0.1732 & 0.1324 & 0.1061 & 0.6180 & 0.8183 \\
& OmniCardio-Medium & PPG
& 0.2043 & 0.1414 & 0.1080 & 0.0812 & 0.7067 & 0.8727 \\
& OmniCardio-Medium-F & PPG
& 0.1840 & 0.1220 & 0.0926 & 0.0662 & 0.7663 & 0.9056 \\
& OmniCardio-Small-M & PPG, ABP
& 0.1370 & 0.1094 & 0.0763 & 0.0651 & 0.8439 & 0.9163 \\
& OmniCardio-Medium-M & PPG, ABP
& \textbf{0.0917} & \textbf{0.0802} & \textbf{0.0499}
& \textbf{0.0454} & \textbf{0.9229} & \textbf{0.9500} \\
\midrule

\multirow{8}{*}{\shortstack{PPG-to-ABP\\translation}}
& ABP-Net~\cite{cheng2021prediction} & PPG
& 7.2966 & 6.3136 & 5.9351 & 5.2785 & 0.9644 & 0.9834 \\
& PPG2ABP~\cite{ibtehaz2022ppg2abp} & PPG
& 5.7520 & 4.8313 & 4.1364 & 3.5441 & 0.9634 & 0.9765 \\
& UniCardio~\cite{chen2026unicardio} & PPG
& 10.1092 & 8.9425 & 8.3707 & 7.6535 & 0.9500 & 0.9826 \\
\cdashline{2-9}[2pt/2pt]
& OmniCardio-Small & PPG
& 9.3655 & 8.1227 & 7.6854 & 6.9144 & 0.9525 & 0.9840 \\
& OmniCardio-Medium & PPG
& 7.0010 & 5.7384 & 5.5767 & 4.7989 & 0.9652 & 0.9879 \\
& OmniCardio-Medium-F & PPG
& 5.3067 & 4.0259 & 4.0442 & 3.2588 & 0.9741 & 0.9908 \\
& OmniCardio-Small-M & PPG, ECG
& 5.3046 & 4.9021 & 4.3956 & 4.1495 & 0.9823 & 0.9906 \\
& OmniCardio-Medium-M & PPG, ECG
& \textbf{3.6278} & \textbf{3.4222} & \textbf{2.9749}
& \textbf{2.8460} & \textbf{0.9896} & \textbf{0.9935} \\
\bottomrule
\end{tabular}%
}
\end{table*}

We next compare OmniCardio with strong specialist models across imputation and translation tasks of increasing difficulty (Table~\ref{tab:cuffless4s-four-task}). For imputation, the observed portions of the target waveform provide a direct reference for reconstructing missing beats. The same task-specific baselines, PulseImpute~\cite{xu2022pulseimpute} and DeepMVI~\cite{bansal2021missing}, apply to both PPG and ECG imputation. Cross-modal translation is more demanding because the entire target waveform must be inferred from a different physiological signal. Here, each specialist is tailored to a specific modality pair. CardioGAN~\cite{sarkar2021cardiogan} and PPGFlowECG~\cite{fang2025ppgflowecg} generate ECG from PPG, whereas ABP-Net~\cite{cheng2021prediction} and PPG2ABP~\cite{ibtehaz2022ppg2abp} generate ABP. Remarkably, OmniCardio handles all combinations of tasks and modalities with a single pretrained backbone. Even without fine-tuning, OmniCardio-Medium rivals specialist models in waveform fidelity, achieving lower RMSE than both specialists for PPG-to-ECG translation.

As each specialist is optimized for a specific task and modality combination, we fine-tune separate copies of OmniCardio-Medium on the same training segments with matched inputs and targets (Table~\ref{tab:cuffless4s-four-task}). Overall, fine-tuned OmniCardio substantially outperforms the strongest specialists in both imputation and translation, reducing RMSE by 10.6\% for PPG imputation and 12.9\% for PPG-to-ECG translation. Multimodal pretraining offers a further advantage when complementary measurements are available. With these signals at inference and no further training, OmniCardio achieves the best performance on every metric across all four tasks, reducing RMSE by 53.0\% on average relative to its performance with a single input. For example, adding PPG and ABP reduces ECG imputation error by 61.5\%, while a single additional modality approximately halves the error in each translation task.

Finally, we examine how accurately OmniCardio reconstructs the spatial patterns of cardiac electrical activity from lead II alone. Post-training OmniCardio-Large on 5.5 million twelve-lead ECG recordings~\cite{koscova2026heedb} yields OmniCardio-12Lead, which generates the remaining eleven leads in parallel. The reconstructed ECG in Fig.~\ref{fig:generation}g captures the predominantly negative QRS complexes in aVR and the transition from deep S waves in V1 and V2 to dominant R waves in V4--V6. On the independent PTB-XL test set~\cite{wagner2020ptbxl}, OmniCardio-12Lead raises the mean zero-lag Pearson correlation across the eleven generated leads from 0.52 for lead-specific linear regression to 0.75 and reduces mean RMSE from 0.304 to 0.265. Both metrics improve across all six precordial leads. The largest gains in correlation occur in the two leads least accurately reconstructed by linear regression, with mean $r$ rising from $-0.24$ to 0.56 in aVL and from 0.02 to 0.72 in V2 (Supplementary Fig.~\ref{fig:appx-12lead}a,b).

\subsection{Vital sign estimation and detection of cardiovascular abnormalities}
\label{sec:downstream}

\begin{figure}[p]
\centering
\figorbox{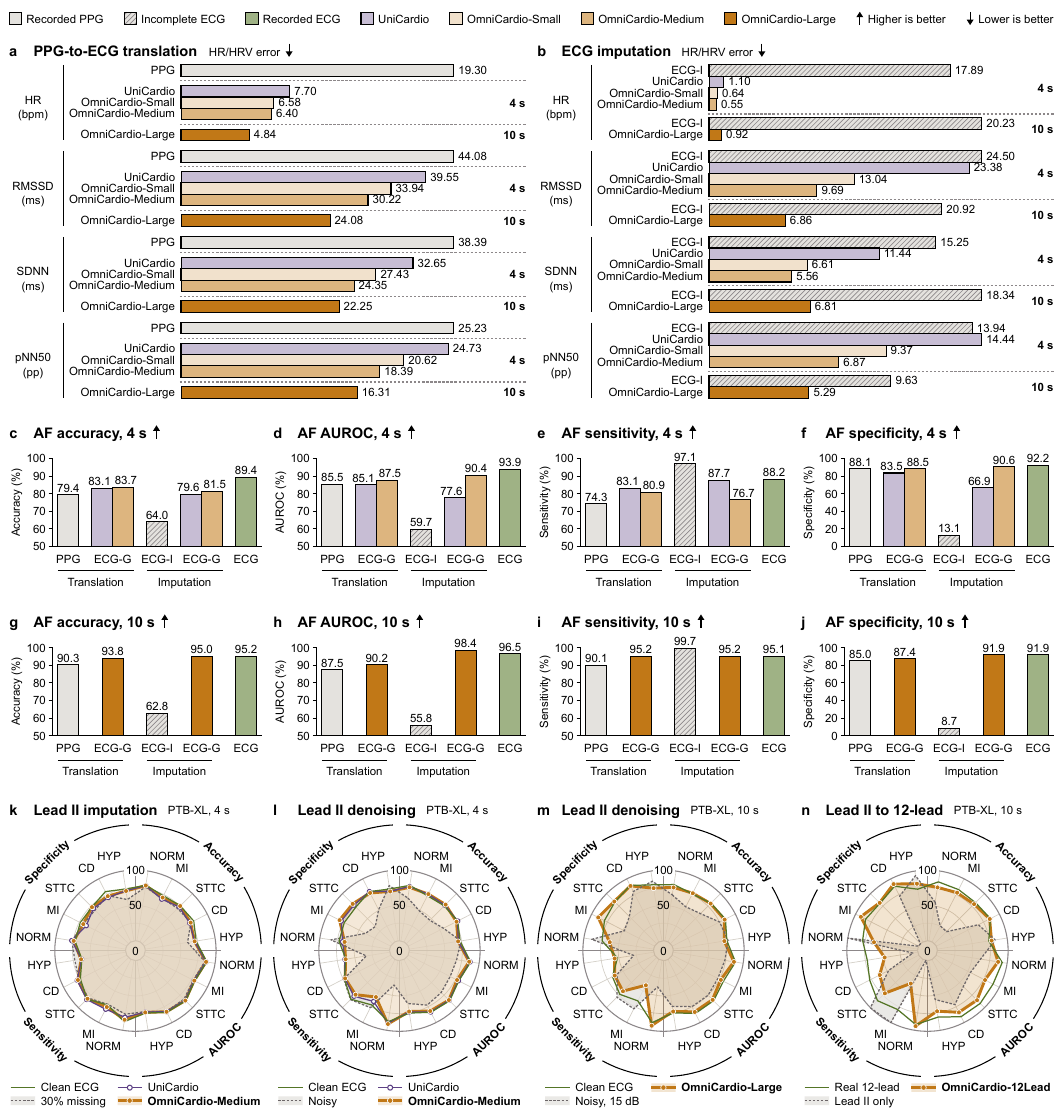}
\caption{\textbf{Vital sign estimation and detection of cardiovascular abnormalities.}
\textbf{a,b}, Heart rate (HR) and heart rate variability (HRV) estimation on WESAD~\cite{schmidt2018wesad} using ECG generated from wrist PPG (\textbf{a}) or restored from incomplete chest ECG (\textbf{b}). Bars show mean absolute errors relative to recorded chest ECG across 15 participants. Baselines use wrist PPG (\textbf{a}) and linearly interpolated ECG (\textbf{b}). pp, percentage points.
\textbf{c--j}, Atrial fibrillation (AF) detection on MIMIC PERform AF~\cite{charlton2022beats} using 6,336 four-second test segments (\textbf{c--f}) and 2,289 ten-second test segments (\textbf{g--j}) from 26 patients. Bars show mean performance across ten patient-level folds. Purple, gold and dark gold denote UniCardio, OmniCardio-Medium and -Large, respectively. ECG-I, incomplete ECG. ECG-G, generated ECG. AUROC, area under the receiver operating characteristic curve.
\textbf{k--n}, Multilabel ECG classification on PTB-XL~\cite{wagner2020ptbxl} following lead II imputation (\textbf{k}), denoising (\textbf{l,m}) and twelve-lead reconstruction (\textbf{n}). The test sets comprise 3,848 segments from 1,706 patients (\textbf{k,l}) and 2,158 recordings from 1,877 patients (\textbf{m,n}). Results are averaged over ten (\textbf{k--m}) or three (\textbf{n}) independently trained diagnostic models held fixed across input conditions. In \textbf{n}, the same twelve-lead classifiers are evaluated on lead II alone and on reconstructed or complete twelve-lead recordings. NORM, normal ECG. MI, myocardial infarction. STTC, ST/T changes. CD, conduction disturbances. HYP, hypertrophy.
}
\label{fig:downstream}
\end{figure}

We investigate how improvements in waveform fidelity translate into more accurate estimation of vital signs and more reliable detection of cardiovascular abnormalities (Fig.~\ref{fig:downstream}). We keep OmniCardio frozen and analyse the generated waveforms using established signal processing algorithms and diagnostic models trained exclusively on recorded signals. On WESAD~\cite{schmidt2018wesad}, we first evaluate HR and HRV estimation using chest ECG as the reference (Fig.~\ref{fig:downstream}a,b). Despite variations in peripheral pulse morphology, R peaks in ECG generated from wrist PPG closely align with those in simultaneously recorded chest ECG (Supplementary Fig.~\ref{fig:appx-downstream}a). With ECG generated by OmniCardio-Large, the MAE in HR is 4.84 beats per minute, 74.9\% lower than the 19.30 obtained directly from wrist PPG. Errors in RMSSD, SDNN and pNN50 are also 35--45\% lower. When 30\% of each ECG segment is missing, imputation from the remaining ECG samples alone yields HR errors of 0.55 and 0.92 beats per minute for four- and ten-second segments, respectively, and reduces HRV errors by 45--67\% relative to linear interpolation.

Preserving beat-to-beat variation is particularly important for detecting atrial fibrillation (AF). In recordings from patients with AF, both translated and imputed ECG waveforms retain the irregular spacing of R peaks (Supplementary Fig.~\ref{fig:appx-downstream}b). On MIMIC PERform AF~\cite{charlton2022beats}, we evaluate AF detection models based on beat counts and interbeat intervals using tenfold patient-level cross-validation (Fig.~\ref{fig:downstream}c--j). Within each fold, we apply the same diagnostic model to incomplete and restored ECG. For four-second segments, restoring a 30\% gap with OmniCardio-Medium raises the area under the receiver operating characteristic curve (AUROC) from 0.597 to 0.904. For ten-second segments, OmniCardio-Large raises the AUROC from 0.558 to 0.984 and specificity from 8.7\% to 91.9\%. Detection accuracy rises from 62.8\% to 95.0\%, nearly matching that of complete ECG (95.2\%). Even when ECG is entirely unavailable, generating ECG from fingertip PPG alone yields an AF detection accuracy of 93.8\%.

Beyond beat timing, the morphology of individual heartbeats carries important diagnostic information. On PTB-XL~\cite{wagner2020ptbxl}, we train diagnostic models on clean lead II recordings to identify five categories, comprising normal ECG, myocardial infarction, ST/T changes, conduction disturbances and hypertrophy (Fig.~\ref{fig:downstream}k--m). We then evaluate these models on clean, degraded and restored ECG from held-out patients. In a recording with complete left bundle branch block, for example, OmniCardio recovers the broad QRS complexes obscured by noise and reconstructs both missing complexes within a 1.2-s gap (Supplementary Fig.~\ref{fig:appx-downstream}c). For four-second segments, imputation recovers 64\% of the macro-averaged AUROC lost, and denoising yields even greater gains. At a signal-to-noise ratio of 15~dB, OmniCardio raises the macro-averaged AUROC from 0.676 to 0.805 for four-second segments and from 0.725 to 0.808 for ten-second segments, recovering 86\% and 76\% of the AUROC lost to noise, respectively.

ECG morphology also varies across leads, each providing a complementary view of cardiac electrical activity. We therefore examine whether reconstructing these spatial patterns from lead II alone enables the use of twelve-lead diagnostic models (Fig.~\ref{fig:downstream}n). Models trained on recorded twelve-lead ECG from PTB-XL achieve a macro-averaged AUROC of only 0.603 when given lead II alone. Generating the remaining eleven leads with OmniCardio-12Lead raises the AUROC to 0.812, closing 72\% of the gap to complete twelve-lead recordings (0.892). The improvement extends across all five diagnostic categories and is particularly pronounced for ST/T changes and myocardial infarction, with AUROC gains of 0.272 and 0.231, respectively (Supplementary Fig.~\ref{fig:appx-12lead}c). Reconstructing complementary views of the same heartbeat thus helps existing diagnostic models exploit information already present in a single lead without additional electrodes.

\subsection{Extending cardiovascular monitoring beyond the observed interval}
\label{sec:extrapolation}

\begin{figure}[p]
\centering
\figorbox{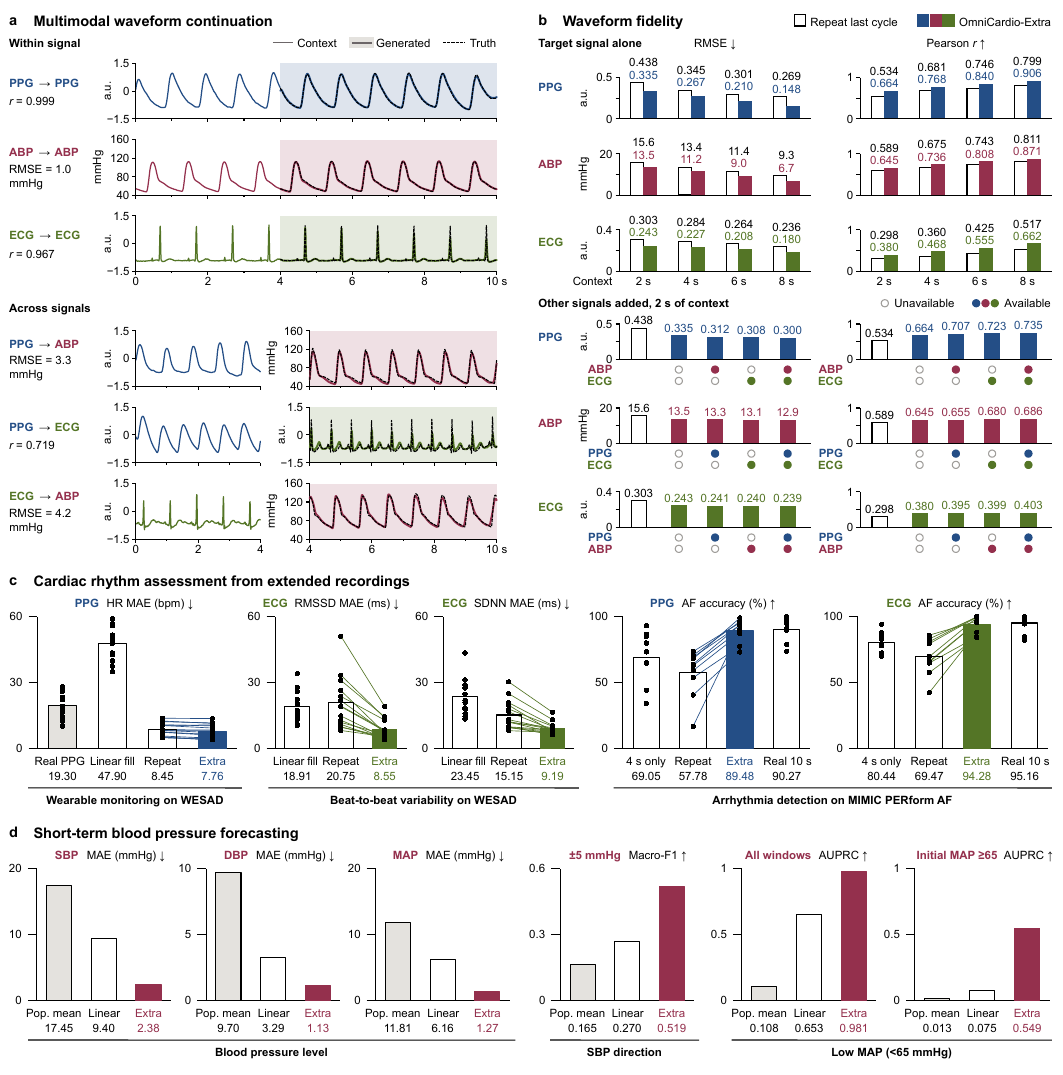}
\caption{\textbf{Waveform continuation enables cardiac rhythm assessment and blood pressure forecasting.}
\textbf{a}, OmniCardio-Extra uses 4~s of a single signal to generate the subsequent 6~s (shaded) within or across modalities. Generated (colour) and recorded (black) waveforms are overlaid. a.u., arbitrary units.
\textbf{b}, Mean RMSE and Pearson's $r$ over the continuation interval across 20,000 PulseDB~\cite{wang2023pulsedb} test segments per setting, varying context length (top) or input modalities with 2~s of context (bottom).
\textbf{c}, HR and HRV estimation on WESAD~\cite{schmidt2018wesad} (716 two-minute blocks from 15 participants) and AF detection on MIMIC PERform AF~\cite{charlton2022beats} (2,289 segments, tenfold patient-level cross-validation). Dots represent participants or folds and lines connect paired results. The 4-s AF baseline masks the remaining 6~s.
In \textbf{a--c}, PPG and ECG undergo zero-phase filtering and min--max normalization over each 10-s segment before context extraction.
\textbf{d}, Forecasting systolic blood pressure (SBP), diastolic blood pressure (DBP) and mean arterial pressure (MAP) in the VitalDB subset of PulseDB (20,000 segments from 2,681 patients). AUPRC, area under the precision--recall curve for predicting low MAP ($<65$~mmHg).
In \textbf{c,d}, 4~s of observation precede 6~s of continuation. We average 50 independent continuations pointwise in \textbf{a,b} and aggregate estimates from individual continuations in \textbf{c,d}.
}
\label{fig:extrapolation}
\end{figure}

OmniCardio-Extra exploits temporal dependencies across successive heartbeats to continue cardiovascular waveforms within and across modalities (Fig.~\ref{fig:extrapolation}a and Supplementary Fig.~\ref{fig:appx-continuation}a). Given four seconds of PPG alone, for example, it generates the subsequent six seconds of PPG, ECG or ABP. On 20,000 held-out ten-second segments from PulseDB~\cite{wang2023pulsedb}, we compare continuation from the target signal alone with repetition of its last observed cardiac cycle (Fig.~\ref{fig:extrapolation}b). Across all three modalities and continuation intervals (2, 4, 6 or 8~s), OmniCardio-Extra achieves higher Pearson's $r$ and reduces RMSE by 13--45\%. With just two seconds of context, adding either complementary signal improves both metrics for every target modality, and using all three signals yields the highest fidelity. Remarkably, this multimodal advantage persists throughout the eight-second continuation, four times the duration of the observation period (Supplementary Fig.~\ref{fig:appx-continuation}b).

We then assess cardiac rhythm in ten-second segments comprising four seconds of recorded PPG or ECG and six seconds of continuation (Fig.~\ref{fig:extrapolation}c). On WESAD~\cite{schmidt2018wesad}, the MAE of HR with continued wrist PPG is 7.76 beats per minute, compared with 8.45 after cycle repetition and 19.30 with the original PPG. For chest ECG, OmniCardio-Extra reduces RMSSD and SDNN errors by 59\% and 39\%, respectively, relative to cycle repetition. On MIMIC PERform AF~\cite{charlton2022beats}, the ten-second diagnostic models achieve AF detection accuracies of 69.05\% for PPG and 80.44\% for ECG with the final six seconds masked. Cycle repetition reduces accuracy to 57.78\% and 69.47\%, whereas OmniCardio-Extra raises it to 89.48\% and 94.28\%, respectively, within one percentage point of complete recordings. With just two seconds of context, adding ECG to PPG reduces HR error by 31\%, while adding PPG to ECG raises AF detection accuracy from 85.0\% to 91.0\% (Supplementary Fig.~\ref{fig:appx-continuation}c).

Waveform continuation further enables short-term forecasting of haemodynamic changes (Fig.~\ref{fig:extrapolation}d). To assess transfer from intensive care to surgery, we apply OmniCardio-Extra to 20,000 segments from 2,681 surgical patients in the independent VitalDB subset of PulseDB~\cite{wang2023pulsedb,lee2022vitaldb}. Given four seconds of ABP, we generate the subsequent six seconds and derive all pressure estimates from the same waveform continuations. MAEs in systolic blood pressure (SBP), diastolic blood pressure (DBP) and mean arterial pressure (MAP) are 2.38, 1.13 and 1.27~mmHg, respectively, representing reductions of 66--79\% relative to linear extrapolation. For predicting the direction of SBP change at thresholds of $\pm5$~mmHg, OmniCardio-Extra nearly doubles the macro-averaged F1 score, from 0.270 to 0.519. Across forecast horizons of 2--8~s, MAP errors range from 1.08 to 1.58~mmHg, 15--45\% lower than those obtained by carrying the initial MAP forward (Supplementary Fig.~\ref{fig:appx-continuation}d).

We next examine whether the arterial waveform carries predictive information beyond the initial pressure level. In two recordings with nearly identical initial MAPs (65.3 and 65.2~mmHg), OmniCardio-Extra correctly predicts a fall below 65~mmHg in one and a rise in the other (Supplementary Fig.~\ref{fig:appx-continuation}d). Across all segments, the area under the precision--recall curve (AUPRC) for predicting MAP below 65~mmHg over the subsequent six seconds reaches 0.981, compared with 0.653 for linear extrapolation (Fig.~\ref{fig:extrapolation}d). To distinguish new falls below this threshold from persistently low pressure, we restrict the analysis to the 17,863 segments with an initial MAP of at least 65~mmHg. In this subgroup, OmniCardio-Extra raises the AUPRC more than sevenfold, from 0.075 with linear extrapolation to 0.549. Across all four forecast horizons, using the full arterial waveform improves AUPRC by 0.22--0.34 over the initial MAP alone (Supplementary Fig.~\ref{fig:appx-continuation}d).

\section{Discussion}\label{sec3}

OmniCardio establishes autoregressive modelling as a scalable foundation for multimodal cardiovascular signal generation. Through next-token prediction, it learns how electrical and haemodynamic signals relate within each heartbeat and evolve across successive beats, unifying signal restoration and cross-modal translation in a single pretrained backbone. Post-training extends generation in space, from a single ECG lead to twelve, and in time, beyond the observed interval. With multimodal pretraining, OmniCardio rivals specialist models in waveform fidelity given the same single input. Adding complementary signals at inference further reduces RMSE by 53\% on average across imputation and translation tasks (Table~\ref{tab:cuffless4s-four-task}). Remarkably, physiological relationships learned from multiple sensors in intensive care also transfer to monitoring with a single wearable sensor. On WESAD, translating wrist PPG into ECG reduces errors in HRV measures by 35--45\% relative to direct estimation from PPG (Fig.~\ref{fig:downstream}a).

Diffusion and autoregression are two dominant paradigms of generative modelling across language, vision and audio~\cite{brown2020language,peebles2023scalable,tian2024visual,borsos2023audiolm}. Our work with UniCardio~\cite{chen2026unicardio} and OmniCardio demonstrates how both capture the joint dynamics of cardiovascular signals. Autoregression naturally follows the temporal order of physiological events during generation while supporting parallel training across target positions. With temporal compression and a shared token vocabulary, we scale pretraining nearly 30-fold to 8,424 hours of recordings (Fig.~\ref{fig:method}). Relative to the diffusion-based counterpart, OmniCardio achieves 7.4 times the pretraining throughput at comparable model sizes and up to 79-fold faster batched inference (Supplementary Table~\ref{tab:efficiency}a,b). It achieves substantially higher waveform fidelity across all 21 imputation and translation settings (Supplementary Tables~\ref{tab:cuffless4s-1-cond}--\ref{tab:cuffless4s-3-cond}). The benefits of scaling increase as less of the target waveform is directly observed, suggesting that larger models better exploit temporal and cross-modal dependencies to infer missing physiological information.

Waveform generation complements physiological foundation models that learn transferable representations for classification and risk prediction~\cite{han2026review,gu2026cardiac}. By modelling the conditional distribution of complete waveforms, OmniCardio learns to reproduce physiological details without specifying in advance which features matter for a particular diagnosis. Restored and synthesized waveforms may improve disease prediction by providing multimodal large language models and medical agents~\cite{chung2026ecgagent} with more complete, higher-quality inputs. Direct inspection of beat timing and morphology also helps clinicians interpret diagnostic predictions. Following an irregular pulse alert~\cite{lubitz2022fitbit}, clinicians could review the inferred ECG and ABP alongside the recorded wrist PPG while a patient is en route to hospital, guiding preliminary assessment and preparations for timely intervention. Inferring multiple high-quality signals from inexpensive wearable sensors also makes everyday monitoring more affordable, especially for communities with limited access to specialized equipment.

Variations in waveform morphology can inform both diagnosis and forecasting. Drawing on multi-modal and cross-lead relationships pretrained on millions of recordings, OmniCardio reconstructs twelve-lead ECG from lead II alone, with improved discrimination of ST/T changes and myocardial infarction (Fig.~\ref{fig:downstream}n). In ambulatory monitoring for ischaemia, comparing reconstructions from different lead combinations may help personalize electrode placement to capture exercise-induced ST-segment changes~\cite{steinberg2017ambulatory}. Our blood pressure forecasts (Supplementary Fig.~\ref{fig:appx-continuation}d) raise a related question about how much predictive information arterial pulse morphology carries beyond MAP alone~\cite{hatib2018hypotension,mulder2024hypotension}. During experimental central hypovolaemia, for example, pulse pressure and stroke volume decline in parallel while MAP remains relatively stable~\cite{convertino2006arterial}. Matching surgical recordings for initial MAP and recent pressure trends can help isolate the contribution of pulse morphology to predicting hypotension.

Beyond cardiovascular monitoring, the shared time axis lends OmniCardio to modelling respiratory influences on peripheral pulses~\cite{charlton2022wearable}, brain--body interactions during changes in arousal~\cite{bolt2025autonomic} and the coupling between electrical and haemodynamic activity in the brain~\cite{li2024neurobolt}. In psychology and cognitive science, recovering beat timing from incomplete ECG or wrist PPG offers a way to relate physiology to behaviour across multiple timescales~\cite{quigley2024heart}. Aligning individual heartbeats with stimuli and feedback can help elucidate how cardiac phase shapes tactile perception~\cite{grund2022respiration} and neural responses to prediction errors during reward-based learning~\cite{fouragnan2024timing}. HRV derived from the same recordings is associated with sustained attention~\cite{luque2016heart} and emotion regulation under stress~\cite{jentsch2020impact}. Across individuals, HR synchrony varies with social familiarity and shared attention~\cite{he2026synchrony} and predicts narrative recall~\cite{perez2021narrative}. Adapting OmniCardio to remote PPG~\cite{dilernia2024webcams,elgendi2026roadmap} supports joint analysis of cardiac synchrony, gaze and facial expressions from the same video recordings.

By combining multimodal waveform generation with efficient inference (Supplementary Table~\ref{tab:efficiency}b), OmniCardio provides an algorithmic basis for tracking cardiovascular responses in real time as everyday activities and social interactions unfold. Evaluating the full processing pipeline on wearable hardware will help establish how model size, numerical precision and sampling strategy jointly shape the trade-offs among waveform fidelity, latency and battery life~\cite{charlton2022wearable,varma2024promises}. As recording conditions change throughout the day, uncertainty estimates calibrated against simultaneous reference recordings can help distinguish changes in beat timing and morphology from fluctuations in signal quality. Over longer periods, generative models are expected to learn subtle departures from each individual's characteristic responses to activity, sleep and recovery. This opens the prospect of personalized, adaptive monitoring in which what we learn from each heartbeat guides how we interpret the next.

\section{Methods}\label{sec4}

\paragraph{Problem formulation and generative framework}
\label{sec:formulation}
\label{sec:framework}

We model the conditional distribution of a target signal modality given the observed signal modalities and a specified task (Fig.~\ref{fig:overview}b,c). Pretraining mainly involves three modalities of cardiovascular signals, $\mathcal{M}=\{\mathrm{PPG},\mathrm{ABP},\mathrm{ECG}\}$, where ECG denotes lead II. For $m\in\mathcal{M}$, the preprocessed signal waveform $\mathbf{x}_m\in\mathbb{R}^{L}$ contains $L$ samples at 125~Hz. A generation setting $(\mathcal{C},k,t)$ specifies a non-empty set of input modalities $\mathcal{C}\subseteq\mathcal{M}$, a task $k$ and a target modality $t\in\mathcal{M}$. Before tokenization, we apply a task-specific observation operator to each input $m\in\mathcal{C}$,
\begin{equation}
\tilde{\mathbf{x}}_m = \mathcal{O}_k(\mathbf{x}_m;m,t) =
\begin{cases}
\mathbf{x}_m + \boldsymbol{\epsilon},
& k = \text{denoising},\ m = t, \\
(\mathbf{1}-\mathbf{g}) \odot \mathbf{x}_m + c\,\mathbf{g},
& k = \text{imputation},\ m = t, \\
\mathbf{x}_m[1{:}L_{\mathrm{p}}],
& k = \text{continuation}, \\
\mathbf{x}_m,
& \text{otherwise},
\end{cases}
\label{eq:observation-operator}
\end{equation}
where $\boldsymbol{\epsilon}\sim\mathcal{N}(\mathbf{0},\sigma^2\mathbf{I}_L)$ with $\sigma^2=10^{-1.5}\lVert\mathbf{x}_t\rVert_2^2/L$ for a nominal signal-to-noise ratio of 15~dB. For imputation, $\mathbf{g}\in\{0,1\}^L$ equals one within a contiguous gap covering 30\% of the segment and zero elsewhere, and $\odot$ denotes element-wise multiplication. We sample the gap onset uniformly over valid positions and replace the missing samples with $c=-1$. For continuation, all inputs share a prefix length $0<L_{\mathrm{p}}<L$.

Denoising and imputation use the degraded target ($t\in\mathcal{C}$) alone or with one or more complementary signals, yielding $3\times2^2=12$ settings per task. Cross-modal translation uses any non-empty subset of the non-target modalities ($t\notin\mathcal{C}$), giving $3\times(2^2-1)=9$ settings. Across all 33 generation settings, CardioCodec encodes each observed input as $\tilde{\mathbf{z}}_m=\mathcal{E}(\tilde{\mathbf{x}}_m;m)$ and the complete clean target as $\mathbf{y}=\mathcal{E}(\mathbf{x}_t;t)$. CardioLM predicts the target tokens autoregressively given the input tokens, task and target modality. CardioCodec decodes the generated sequence $\hat{\mathbf{y}}$ as $\hat{\mathbf{x}}_t=\mathcal{D}(\hat{\mathbf{y}};t)$. Supplementary Table~\ref{tab:training-setup} summarizes architectures and training configurations.

\paragraph{CardioCodec for multimodal signal tokenization}
\label{sec:codec}

CardioCodec combines modality-specific encoders and decoders~\cite{chen2026unicardio} with shared modules for compression, quantization and expansion. Each encoder concatenates the outputs of six parallel one-dimensional convolutions with different kernel sizes and 48 channels each, yielding 288 features per sample. Four temporal convolutions compress the sequence to $N=L/r_{\mathrm{c}}$ frames, giving 100 frames for 4-s segments ($r_{\mathrm{c}}=5$) and 125 for 10-s segments ($r_{\mathrm{c}}=10$). Three pointwise convolutions then reduce the feature dimension from 288 to 144, 72 and finally $d_z=8$. Within each compressor, we apply group normalization~\cite{wu2018group} followed by a Gaussian error linear unit (GELU)~\cite{hendrycks2016gaussian} between successive convolutions. We discretize the resulting frames $\mathbf{h}_n\in\mathbb{R}^{d_z}$, $n=1,\ldots,N$, by residual vector quantization~\cite{zeghidour2022soundstream}. Each of the $Q=3$ levels has its own codebook of $V=64$ vectors $\mathbf{e}^{(q)}_j\in\mathbb{R}^{d_z}$ shared across modalities. Starting with $\mathbf{r}^{(0)}_n=\mathbf{h}_n$, we subtract the nearest codebook vector from the current residual at each level $q=0,\ldots,Q-1$,
\begin{equation}
\begin{aligned}
z^{(q)}_n &=
\operatorname*{arg\,min}_{1\leq j\leq V}
\big\lVert \mathbf{r}^{(q)}_n -
\mathbf{e}^{(q)}_j \big\rVert_2, \\
\mathbf{v}^{(q)}_n &=
\mathbf{e}^{(q)}_{z^{(q)}_n}, \qquad
\mathbf{r}^{(q+1)}_n =
\mathbf{r}^{(q)}_n-\mathbf{v}^{(q)}_n,
\end{aligned}
\label{eq:rvq}
\end{equation}
where $z_n^{(q)}$ indexes the selected vector $\mathbf{v}_n^{(q)}$. We initialize codebooks by $k$-means clustering, update their entries using an exponential moving average and propagate gradients with a straight-through estimator~\cite{oord2017neural}.

During codec training, we sum the selected vectors, $\mathbf{h}^{\mathrm{rec}}_n=\sum_{q=0}^{Q-1}\mathbf{v}^{(q)}_n$. Shared convolutions and transposed convolutions restore the feature dimension and temporal resolution before a modality-specific decoder reconstructs the waveform. For a reference waveform $\mathbf{x}$ and its reconstruction $\mathbf{x}^{\mathrm{rec}}$, we combine errors in amplitude and local slope with a commitment loss at each level,
\begin{equation}
\begin{aligned}
\mathcal{L}_{\mathrm{codec}}
={}& \frac{1}{L}
\big\lVert \mathbf{x}^{\mathrm{rec}}-\mathbf{x} \big\rVert_1
+ \frac{\lambda_{\Delta}}{L-1}
\big\lVert \Delta\mathbf{x}^{\mathrm{rec}}-\Delta\mathbf{x}
\big\rVert_1 \\
&+ \frac{\beta}{QNd_z}
\sum_{q=0}^{Q-1}\sum_{n=1}^{N}
\big\lVert \mathbf{r}^{(q)}_n -
\mathrm{sg}\big[\mathbf{v}^{(q)}_n\big]
\big\rVert_2^2,
\end{aligned}
\label{eq:codec-loss}
\end{equation}
where $(\Delta\mathbf{x})_i=x_{i+1}-x_i$ for $i=1,\ldots,L-1$, $\mathrm{sg}[\cdot]$ denotes the stop-gradient operator and $\lambda_{\Delta}=\beta=0.5$. We sample waveforms across modalities from the training split and train CardioCodec for 200 epochs using AdamW~\cite{loshchilov2019decoupled}. We freeze the final checkpoint throughout CardioLM training. For both inputs and targets, CardioLM uses only the first quantization level, so $\mathbf{z}_m=\mathcal{E}(\mathbf{x}_m;m)=(z_1^{(0)},\ldots,z_N^{(0)})$ contains one token per frame. CardioCodec maps each predicted token $\hat{y}_n$ to its first-level codebook vector $\mathbf{e}^{(0)}_{\hat{y}_n}$ before expansion and reconstruction.

\paragraph{CardioLM for autoregressive signal generation}
\label{sec:cardiolm}

For each setting $(\mathcal{C},k,t)$, CardioLM constructs the prefix $\mathbf{s}$ from input slots, a task token and a target start token,
\begin{equation}
\mathbf{s}_m =
\big(\langle m\rangle,\tilde{\mathbf{z}}_m,\langle/m\rangle\big),\qquad
\mathbf{s} =
\big(\mathbf{s}_{\mathrm{PPG}},\mathbf{s}_{\mathrm{ABP}},\mathbf{s}_{\mathrm{ECG}},\langle k\rangle,\langle t\rangle\big).
\label{eq:sequence}
\end{equation}
For $m\notin\mathcal{C}$, $\tilde{\mathbf{z}}_m$ is empty and both boundary tokens remain. The target start token $\langle t\rangle$ reuses the target modality's opening token. The slots occupy $P=|\mathcal{C}|N+6$ positions, giving a prefix length of $P+2$. Attention is bidirectional across these slots and causal thereafter~\cite{dong2019unified}. With positions indexed from 1, token $i$ can attend to token $j$ if and only if $j\leq i$ or $\max(i,j)\leq P$.

Each transformer layer of width $d$ uses eight attention heads, a feed-forward network of hidden width $4d$ with GELU activation, pre-layer normalization and residual connections~\cite{vaswani2017attention,xiong2020layer}. To align modalities, we adapt rotary position embeddings~\cite{su2024roformer} by combining a shared time index $\tau_i$ with a modality-specific phase offset $\phi_i$. Within each head ($d_{\mathrm{h}}=d/8$), we apply layer normalization to queries and keys before rotating each dimension pair ${(2j,2j+1)}$ by ${\vartheta_{i,j}=\tau_i\omega_j+\phi_i}$, where ${\omega_j=10000^{-2j/d_{\mathrm{h}}}}$ and ${j=0,\ldots,d_{\mathrm{h}}/2-1}$. During pretraining, we set $\tau_i=n$ for the $n$-th signal token in each occupied slot and in the target sequence. Slot opening and closing tokens have indices $0$ and $N+1$, respectively. Both task and target start tokens have index $0$. Phase offsets are $\pi/2$, $\pi$ and $3\pi/2$ for PPG, ABP and ECG tokens, respectively, including their boundary tokens, and zero for the task token.

A shared linear layer maps hidden states to logits over the $V$ signal tokens. We predict $y_1$ from the state at $\langle t\rangle$ and $y_n$ from the state at $y_{n-1}$ for $n>1$. Let $\theta$ denote the CardioLM parameters and $\mathbf{y}_{<n}$ the preceding target tokens. We factorize the conditional distribution and minimize cross-entropy over target tokens alone,
\begin{equation}
\begin{aligned}
p_\theta(\mathbf{y}\mid\mathbf{s})
&=\prod_{n=1}^{N}p_\theta(y_n\mid\mathbf{s},\mathbf{y}_{<n}),\\
\mathcal{L}_{\mathrm{LM}}
&=-\mathbb{E}_{(\mathbf{s},\mathbf{y})}
\left[\frac{1}{N}\sum_{n=1}^{N}
\log p_\theta(y_n\mid\mathbf{s},\mathbf{y}_{<n})\right].
\end{aligned}
\label{eq:lm-loss}
\end{equation}
Teacher forcing~\cite{williams1989learning} supplies the preceding ground-truth tokens, enabling parallel computation of all target losses.

Following our continual learning paradigm~\cite{chen2026unicardio}, we progressively introduce settings with one, two and three input modalities over four pretraining stages. At stage $a$, we sample the input count $b=|\mathcal{C}|$ with probability $\Pi_{a,b}$, where
\[
\boldsymbol{\Pi} =
\begin{pmatrix}
1 & 0 & 0 \\
1/2 & 1/2 & 0 \\
1/4 & 1/4 & 1/2 \\
1/3 & 1/3 & 1/3
\end{pmatrix}.
\]
With one or two inputs, we sample denoising, imputation and translation with probabilities $1/4$, $1/4$ and $1/2$, respectively. With three inputs, denoising and imputation are equally likely. Given $b$ and $k$, we sample uniformly from compatible pairs $(\mathcal{C},t)$ and resample noise and gaps each epoch.
We pretrain OmniCardio-Small and -Medium on 4-s Cuffless BP segments for 800 epochs (200 per stage) and OmniCardio-Large on 10-s PulseDB segments for 100 epochs (25 per stage). We use AdamW with one cosine schedule ($10^{-4}$ to $10^{-6}$) across stages and retain the final checkpoint. For each of the four single-input benchmarks, we fine-tune a separate copy of CardioLM from OmniCardio-Medium on Cuffless BP (\texttt{-F}). We decrease the learning rate from $10^{-4}$ to $10^{-6}$ over 30 epochs and select the checkpoint with the lowest validation cross-entropy. Multimodal conditioning (\texttt{-M}) requires no further training.

\paragraph{Post-training for continuation and twelve-lead reconstruction}

We post-train CardioLM from OmniCardio-Large with CardioCodec frozen. OmniCardio-Extra adds a fourth task token for waveform continuation. For each 10-s segment, we sample a common context length $N_{\mathrm{p}}$ uniformly from $\{25,\ldots,100\}$ tokens (2--8~s). We draw $|\mathcal{C}|$ according to $\boldsymbol{\Pi}$ and sample uniformly from compatible pairs $(\mathcal{C},t)$, allowing continuation within and across modalities. CardioCodec separately encodes the first $L_{\mathrm{p}}=10N_{\mathrm{p}}$ samples of each input and the subsequent target interval $\mathbf{x}_t[L_{\mathrm{p}}{+}1{:}L]$. The input slots now occupy $P=|\mathcal{C}|N_{\mathrm{p}}+6$ positions. We set $\tau_i=N_{\mathrm{p}}+n$ for the $n$-th target token and average cross-entropy over the $N-N_{\mathrm{p}}$ target tokens, with $N=125$. We train for 40 epochs (10 per stage) on the PulseDB pretraining split and retain the final checkpoint.

OmniCardio-12Lead takes lead II alone as input. We retain the translation task token and initialize a new target start token with the embedding of the ECG opening token. CardioCodec maps the eleven target waveforms (rows of $\mathbf{X}\in\mathbb{R}^{11\times L}$) to columns of $\mathbf{Y}=(y_{n,\ell})\in\{1,\ldots,V\}^{N\times11}$. At each of $N=125$ autoregressive steps, CardioLM predicts one token per target lead in parallel from a shared hidden state $\mathbf{f}_n\in\mathbb{R}^d$. We obtain $\mathbf{f}_1$ at the target start token. For $n>1$, we concatenate the eleven token embeddings from step $n-1$ and project them from $11d$ to $d$ dimensions for step $n$. We initialize this linear projection to average the embeddings. For each target lead $\ell$, the logits and token probabilities are
\begin{equation}
\begin{aligned}
\mathbf{a}_{n,\ell}
&=
\mathbf{W}(\mathbf{f}_n+\mathbf{u}_\ell)
+\mathbf{b}
+\mathbf{B}_\ell\mathbf{A}_\ell\mathbf{f}_n,\\
p_\theta(y_{n,\ell}=v\mid\mathbf{s},\mathbf{Y}_{<n})
&=
\big[\mathrm{softmax}(\mathbf{a}_{n,\ell})\big]_v,
\end{aligned}
\label{eq:12lead-readout}
\end{equation}
where $\mathbf{Y}_{<n}$ contains all target tokens from preceding steps and $v\in\{1,\ldots,V\}$. We augment the shared pretrained output layer $(\mathbf{W},\mathbf{b})$ with a lead-specific embedding $\mathbf{u}_\ell\in\mathbb{R}^d$ and a low-rank update~\cite{hu2022lora} parameterized by $\mathbf{A}_\ell\in\mathbb{R}^{16\times d}$ and $\mathbf{B}_\ell\in\mathbb{R}^{V\times16}$. We initialize $\mathbf{B}_\ell$ to zero. We jointly optimize the CardioLM parameters on HEEDB for 30 epochs, averaging cross-entropy over target leads and time steps. At inference, CardioCodec decodes each lead separately, and we combine the eleven generated waveforms with the recorded lead II.

\paragraph{Training datasets and preprocessing}
\label{sec:setup}

All models process waveforms at 125~Hz. We independently rescale each PPG and ECG segment to $[-1,1]$ by min--max normalization and map each ABP value $x$ in mmHg to $(x-100)/50$. For Cuffless BP~\cite{kachuee2015cuffless}, we follow the signal preprocessing pipeline of UniCardio~\cite{chen2026unicardio}. PPG and ECG undergo fifth-order Butterworth high-pass filtering at 0.5~Hz and powerline filtering at 50~Hz. We correct inverted ECG polarity and screen ECG quality using a signal quality index. We exclude segments with sample entropy~\cite{richman2000physiological} above the modality-specific threshold (0.2 for PPG and ABP, 0.3 for ECG). We randomly split the 305,581 eligible 4-s segments into 265,581 for training and 20,000 each for validation and testing. All 4-s models and baselines use the same split.

For OmniCardio-Large and -Extra, we use 10-s segments from 2,341 patients in PulseDB v2.0~\cite{wang2023pulsedb}. We apply successive third-order zero-phase Butterworth band-pass filters to PPG (0.05--20 and 0.5--20~Hz) and ECG (0.05--40 and 0.5--40~Hz), normalizing after each pass. Each ECG pass includes a 60-Hz notch filter (quality factor 30). ABP remains unfiltered. The patient-level split yields 3,032,738 training, 379,091 validation and 379,093 test segments, with 20,000 validation segments per setting. For OmniCardio-12Lead, we screen 10-s HEEDB recordings~\cite{koscova2026heedb} for signal saturation, flat intervals and insufficient R peaks in lead II. We resample each lead to 125~Hz by polyphase filtering, apply the same 0.5--40~Hz band-pass and 60-Hz notch filters and normalize each lead independently. A patient-level split (90\%, 5\%, 5\%) yields 5,520,491 training, 304,158 validation and 308,198 test recordings.

\paragraph{Decoding and evaluation of waveform fidelity}

CardioLM processes the prefix $\mathbf{s}$ once and caches the attention keys and values at each layer. Subsequent steps process only the latest token or, for OmniCardio-12Lead, the joint projection of the eleven token embeddings from the preceding step. Greedy decoding selects the most probable token at each step, separately for each target lead. To estimate the conditional mean waveform, we sample 50 independent token sequences at temperature 1, decode each with CardioCodec and average the waveforms pointwise. We benchmark pretraining throughput and inference speed on a single RTX 5090 GPU.

We evaluate the 4-s models on all 20,000 Cuffless BP test segments and OmniCardio-Medium, -Large and -Extra on the same 20,000 segments randomly sampled from the MIMIC-III test split of PulseDB. We use the released UniCardio checkpoint~\cite{chen2026unicardio} with 50 denoising steps per draw. For 10-s recordings, UniCardio and OmniCardio-Medium process three 4-s windows starting at 0, 3 and 6~s, averaging predictions pointwise where windows overlap. Single-waveform comparisons use greedy decoding for OmniCardio and one draw per segment for UniCardio. For benchmarks in Table~\ref{tab:cuffless4s-four-task}, we use 50-sample means for both models and additionally filter generated and recorded ECG for PPG-to-ECG translation (third-order zero-phase Butterworth, 0.5--40~Hz). We train the six specialists from scratch on Cuffless BP, matching the number of optimization steps allocated to each setting during OmniCardio pretraining.

Let $\hat{x}_i$ and $x_i$ denote generated and recorded amplitudes at sample $i$ and $\Omega$ the indices in the evaluation interval. At zero lag, we compute RMSE and MAE as
\begin{equation}
\mathrm{RMSE} =
\sqrt{\frac{1}{\lvert\Omega\rvert}\sum_{i\in\Omega}(\hat{x}_i-x_i)^2},
\qquad
\mathrm{MAE} =
\frac{1}{\lvert\Omega\rvert}\sum_{i\in\Omega}\lvert\hat{x}_i-x_i\rvert.
\label{eq:rmse-mae}
\end{equation}
We quantify waveform correlation using Pearson's $r$,
\begin{equation}
r =
\frac{\sum_{i\in\Omega}
(\hat{x}_i-\overline{\hat{x}})(x_i-\bar{x})}
{\sqrt{\sum_{i\in\Omega}(\hat{x}_i-\overline{\hat{x}})^2}
 \sqrt{\sum_{i\in\Omega}(x_i-\bar{x})^2}},
\label{eq:pearson}
\end{equation}
where bars denote means over $\Omega$. For each integer shift $\delta$ from $-10$ to $10$ samples ($\pm80$~ms), we recompute each metric using only pairs $(\hat{x}_{i+\delta},x_i)$ with both indices in $\Omega$. We determine minimum RMSE, minimum MAE and maximum $r$ independently per segment before averaging across segments. We weight settings equally when averaging relative reductions in zero-lag RMSE.

We score denoising and translation over the full segment and imputation within the missing 30\%. In the full-segment analysis of all 33 generation settings (Supplementary Tables~\ref{tab:cuffless4s-1-cond}--\ref{tab:cuffless4s-3-cond}), we score model predictions at both masked and unmasked positions for imputation. For this analysis, we apply zero-phase Butterworth band-pass filters to generated and recorded PPG (fourth order, 0.5--20~Hz) and ECG (third order, 0.5--40~Hz), leaving ABP unfiltered. ABP errors are in mmHg unless otherwise indicated. We score CardioCodec reconstructions using the first quantization level alone or all three levels without further filtering, rescaling or alignment. For twelve-lead reconstruction, we fit an affine mapping from lead II to each target lead by ordinary least squares across all HEEDB training samples. On the HEEDB and PTB-XL test sets, we compare these mappings with greedy predictions from OmniCardio-12Lead using zero-lag RMSE and $r$, averaged first across 10-s recordings and then across the eleven target leads.

\paragraph{Evaluation of cardiovascular monitoring}

We keep OmniCardio frozen and analyse generated ECG with signal processing algorithms and diagnostic models developed for recorded signals. For 4-s segments, we follow Cuffless BP preprocessing, using NeuroKit2~\cite{makowski2021neurokit2} to clean ECG before standardization, polarity correction and min--max normalization. For 10-s recordings, filtering and normalization follow the PulseDB procedure for OmniCardio-Large and -Extra and the HEEDB procedure for OmniCardio-12Lead. On WESAD and MIMIC PERform AF, we generate ECG from PPG alone or impute a randomly positioned 30\% gap using ECG alone. Downstream imputation replaces only missing samples. For AF detection from translated or imputed ECG and for single-lead classification, we normalize the pointwise mean of 50 independent draws to $[-1,1]$.

\textbf{Heart rate and heart rate variability.}
We resample paired wrist PPG and chest ECG from 15 WESAD participants~\cite{schmidt2018wesad} to 125~Hz and divide the recordings into 716 non-overlapping 120-s blocks of consecutive 4-s or 10-s segments. For each of 50 independent draws, we normalize generated ECG segments to $[-1,1]$ and concatenate them within blocks. We detect ECG R peaks and PPG systolic peaks with NeuroKit2~\cite{nabian2018feature,elgendi2013systolic} and correct artefacts using the Kubios algorithm~\cite{lipponen2019robust}. We estimate HR from 120-s beat counts for wrist PPG and linearly interpolated ECG and from mean interbeat intervals in 20-s windows for generated ECG, applying the corresponding estimator to the chest ECG reference. We calculate HRV in six non-overlapping 20-s windows per block. For interval-based estimates, we exclude peaks within 0.5~s of window boundaries and intervals outside 300--2,000~ms. We replace intervals deviating by more than 20\% from the local median (up to 11 intervals) with that median. Let $I_1,\ldots,I_K$ denote the retained interbeat intervals within a window and $\Delta_1,\ldots,\Delta_J$ the successive differences, omitting pairs separated by excluded intervals. We compute
\begin{equation}
\begin{aligned}
\mathrm{RMSSD} &=
\sqrt{\frac{1}{J}\sum_{j=1}^{J}\Delta_j^2},\\
\mathrm{SDNN} &=
\sqrt{\frac{1}{K-1}\sum_{k=1}^{K}(I_k-\bar{I})^2},\\
\mathrm{pNN50} &=
\frac{100}{J}\sum_{j=1}^{J}
\mathbf{1}\big[\lvert\Delta_j\rvert>50~\mathrm{ms}\big],
\end{aligned}
\label{eq:hrv}
\end{equation}
where $\bar{I}$ is the mean interbeat interval. For generated ECG, we take the median of each measure across draws within each window before computing absolute errors relative to chest ECG. We average errors first within blocks, then within participants and finally across participants with equal weight. Errors are in beats per minute (HR), milliseconds (RMSSD and SDNN) or percentage points (pNN50).

\textbf{Atrial fibrillation detection.}
We partition paired PPG and ECG from 35 patients in MIMIC PERform AF~\cite{charlton2022beats} into non-overlapping 4-s and 10-s segments that inherit the recording label. We apply NeuroKit2 cleaning with powerline filtering at 50 and 60~Hz, respectively, and screen for invalid signals and poor-quality ECG~\cite{zhao2018sqi}. We exclude 4-s segments with both low normalized PPG variance ($<0.08$) and low dominant frequency ($<0.75$~Hz), and 10-s segments with sample entropy above 0.3 for PPG or 0.4 for ECG. In tenfold cross-validation, training, validation and test patients are disjoint within folds. Of 33 retained patients, seven contribute only to training and 26 contribute test data once each, yielding 6,336 four-second and 2,289 ten-second test segments.
From beats detected by NeuroKit2, we extract the beat count, an indicator of at least three beats, the median and standard deviation of interbeat intervals, the standard deviation divided by the median and the mean absolute difference between successive intervals. For each duration and fold, we standardize features using training-set statistics and fit separate $\ell_2$-regularized logistic regression models to recorded ECG and PPG with balanced class weights. We hold each classifier fixed across input conditions for its modality. We report unweighted means across folds for AUROC, accuracy, sensitivity and specificity, using a probability threshold of 0.5 for the latter three metrics.

\textbf{Multilabel ECG classification.}
On PTB-XL v1.0.3~\cite{wagner2020ptbxl,wagner2022ptbxl}, we resample the 500-Hz recordings to 125~Hz and exclude 411 without diagnostic superclass labels. We use patient-level folds 1--8 for training, 9 for validation and 10 for testing. For 4-s evaluation, we exclude recordings with unacceptable ECG quality~\cite{zhao2018sqi} and divide the first 8~s of lead II into two segments, yielding 3,848 test segments. We use all 2,158 eligible 10-s test recordings. For each duration, we train VGG-16 classifiers~\cite{simonyan2014very} with batch normalization on clean lead II using binary cross-entropy, Adam~\cite{kingma2015adam} and early stopping. We evaluate imputation of a 30\% gap in 4-s segments and denoising at 15~dB for both durations.
We train ResNet-18 classifiers~\cite{he2016deep} on complete twelve-lead ECG for 50 epochs using binary cross-entropy and AdamW. We evaluate the classifiers on lead II alone, ECG reconstructed by OmniCardio-12Lead using greedy decoding and complete twelve-lead ECG. To assess compression, we also reconstruct the eleven recorded target leads using only the first quantization level of CardioCodec. All conditions retain the recorded lead II. We choose class-specific thresholds on clean validation ECG by maximizing F1 for 10-s single-lead models and Youden's index~\cite{youden1950index} for all other PTB-XL models. With weights and thresholds fixed across conditions, we compute AUROC from continuous scores and accuracy, sensitivity and specificity at the selected thresholds. We average each metric across models within each category and compute macro-averaged AUROC as the unweighted mean across the five categories. We express the gain over degraded ECG or lead II alone as a fraction of the corresponding gap to complete recordings.

\paragraph{Evaluation of waveform continuation}

We apply zero-phase filtering and min--max normalization to each complete 10-s PPG and ECG segment before extracting the observed prefix. ABP undergoes only fixed scaling. Given 2, 4, 6 or 8~s of context on PulseDB, we score the pointwise mean of 50 independent continuations from OmniCardio-Extra using zero-lag RMSE and Pearson's $r$ over the remaining interval. With 2~s of context, we compare paired scores with and without complementary signals for each subsequent second. For waveform and rhythm analyses, we use repetition of the last observed cycle as a baseline. We estimate its duration from the autocorrelation of the prefix, selecting the earliest peak at lags of 0.30--1.50~s reaching at least 90\% of the highest peak in this range. For the primary rhythm and blood pressure analyses, we generate 6~s from 4~s of the target signal alone and analyse each of the 50 continuations before aggregating estimates.

\textbf{Cardiac rhythm.}
We append each continuation to its recorded prefix and normalize the completed waveform to $[-1,1]$ before applying the same detectors and classifiers. On WESAD, we concatenate twelve consecutive 10-s segments per draw and estimate HR by dividing the 120-s wrist PPG beat count by two. For chest ECG, we detect R peaks and correct interbeat intervals within each 10-s segment, pooling intervals and within-segment successive differences across the block to compute RMSSD and SDNN. For each block and measure, we compare the median across valid draws with the complete chest ECG reference and average absolute errors equally across 716 blocks. The linear baseline interpolates between successive prefixes within each block and extends the last observed value across the final gap.
On MIMIC PERform AF, we apply the frozen 10-s classifier for each modality and fold. We classify a segment as AF if the mean predicted probability across draws is at least 0.5 and average accuracy across ten folds. The 4-s baseline masks the final 6~s with $-1$ before applying the same classifier. We also compare the target signal alone with combined PPG and ECG for HR and RMSSD on WESAD (2~s of context) and AF detection on MIMIC PERform AF (2, 4, 6 or 8~s).

\textbf{Blood pressure forecasting.}
From the VitalDB subset of PulseDB~\cite{wang2023pulsedb,lee2022vitaldb}, we sample 20,000 segments from 2,681 surgical patients, taking up to eight evenly spaced segments per patient. We screen for signal quality, plausible pressures and agreement in beat counts across modalities, requiring at least two annotated ABP peaks in the first 4~s and three in the final 6~s. We detect beats separately in the observed ABP, each continuation and the recorded reference. After low-pass filtering at 8~Hz, consecutive diastolic troughs 0.304--2~s apart with prominence $\geq5$~mmHg delimit complete beats. We derive SBP and DBP from the mean beat-wise maxima and minima of unfiltered ABP, respectively, and MAP from its time average over each interval. We average valid estimates across draws before computing MAE over the forecast interval alone.
The population baseline uses mean pressures from the final 6~s of training segments. For linear extrapolation, we regress beat-wise pressures on beat midpoint time over the first 4~s and evaluate each line at the forecast midpoint (7~s). With fewer than two complete observed beats, we carry the initial pressure forward.

We classify predicted and recorded SBP changes relative to the initial 4-s measurement as rising ($\geq5$~mmHg), falling ($\leq-5$~mmHg) or stable and report macro-averaged F1. Analyses of SBP, DBP and the direction of SBP change use 19,752 segments with valid measurements across all methods.
We define low MAP as mean ABP below 65~mmHg over the forecast interval. We compute AUPRC as average precision, using the fraction of continuations with low MAP for OmniCardio-Extra and the negative of predicted MAP for each baseline. For 6-s forecasts, we assess MAP error and low-MAP prediction on all 20,000 segments and repeat the latter analysis on the 17,863 segments with initial MAP $\geq65$~mmHg. With 2, 4, 6 or 8~s of context, the no-change baseline carries the observed MAP forward. At each horizon, we assess MAP error on all segments and predict new low MAP only in those with observed MAP $\geq65$~mmHg. In each blood pressure analysis, we weight each of a patient's $n$ eligible segments by $1/n$.

\backmatter

\section*{Data Availability}
All datasets used in this study are publicly available, including \href{https://doi.org/10.24432/C5B602}{Cuffless BP}, \href{https://github.com/pulselabteam/PulseDB}{PulseDB}, \href{https://bdsp.io/content/heedb/}{HEEDB}, \href{https://doi.org/10.24432/C57K5T}{WESAD}, \href{https://doi.org/10.5281/zenodo.6807402}{MIMIC PERform AF} and \href{https://doi.org/10.13026/kfzx-aw45}{PTB-XL}.

\section*{Code Availability}
The source code and pretrained model weights for OmniCardio are available at \url{https://github.com/THU-NeuroML/OmniCardio}.

\section*{Acknowledgments}
This work was supported by the NSFC Project (No.~T2622023) and the Beijing Nova Program (No.~202604841279).

\section*{Author Contributions Statement}
Z.W., Y.M. and L.W. conceived the project.
Z.W. and Y.M. designed the computational model.
Z.W. and Y.M. performed the main experiments.
Z.W., Y.M. and L.W. analysed the results.
Z.W., Y.M. and L.W. wrote the manuscript.
All authors discussed the results and revised the manuscript.
Y.M. and L.W. supervised the project.

\section*{Competing Interests Statement}
The authors declare no competing interests.

\providecommand{\burl}[1]{%
  \begingroup
  \def\texttildelow{\string~}%
  \expanded{\noexpand\url{#1}}%
  \endgroup}
\bibliography{sn-bibliography}

\clearpage

\begin{appendices}
\renewcommand*{\theHtable}{appendix.\thesection.\arabic{table}}

\renewcommand{\thefigure}{\arabic{figure}}
\renewcommand{\thetable}{\arabic{table}}
\renewcommand{\theHfigure}{supp.\arabic{figure}}
\renewcommand{\theHtable}{supp.\arabic{table}}
\renewcommand{\figurename}{Supplementary Fig.}
\renewcommand{\tablename}{Supplementary Table}

\section*{Supplementary Information}
\addcontentsline{toc}{section}{Supplementary Information}

\begin{figure}[!htp]
\centering
\figorbox{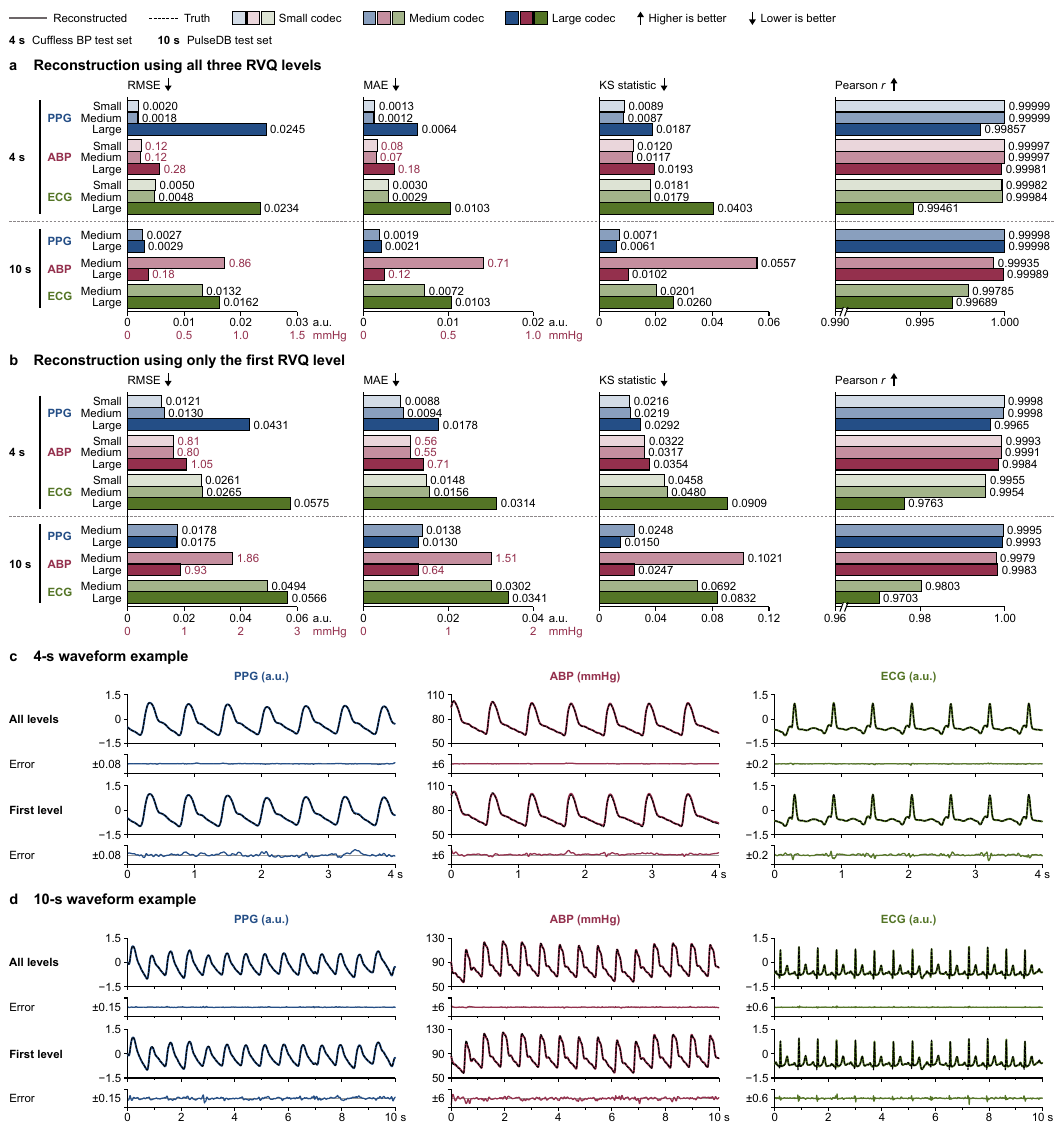}
\caption{\textbf{CardioCodec reconstruction fidelity across datasets and segment lengths.}
\textbf{a,b}, Reconstruction using all three residual vector quantization (RVQ) levels (\textbf{a}) or only the first level used by CardioLM (\textbf{b}). Bars show means across 20,000 test segments per dataset for 4-s Cuffless BP~\cite{kachuee2015cuffless} recordings (top) and 10-s PulseDB~\cite{wang2023pulsedb} recordings (bottom). The Small and Medium codecs are trained on Cuffless BP and the Large codec on PulseDB. We evaluate reconstructions without further filtering, rescaling or temporal alignment. With the first level alone, mean Pearson's $r$ exceeds 0.99 for PPG and ABP and 0.97 for ECG across both datasets.
\textbf{c,d}, Recorded (black dashed line) and reconstructed (coloured line) waveforms for the Medium codec on a 4-s Cuffless BP segment (\textbf{c}) and the Large codec on a 10-s PulseDB segment (\textbf{d}). Traces below each waveform show the reconstruction error (reconstructed minus recorded), with the axis range indicated on the left.
RMSE, root mean squared error. MAE, mean absolute error. KS, two-sample Kolmogorov--Smirnov statistic comparing recorded and reconstructed amplitude distributions. Amplitude errors are in arbitrary units (a.u.) for PPG and ECG and in mmHg for ABP (red values and axis labels, 1~a.u. = 50~mmHg). The axes for Pearson's $r$ are truncated.
}
\label{fig:appx-codec}
\end{figure}

\begin{figure}[!htp]
\centering
\figorbox{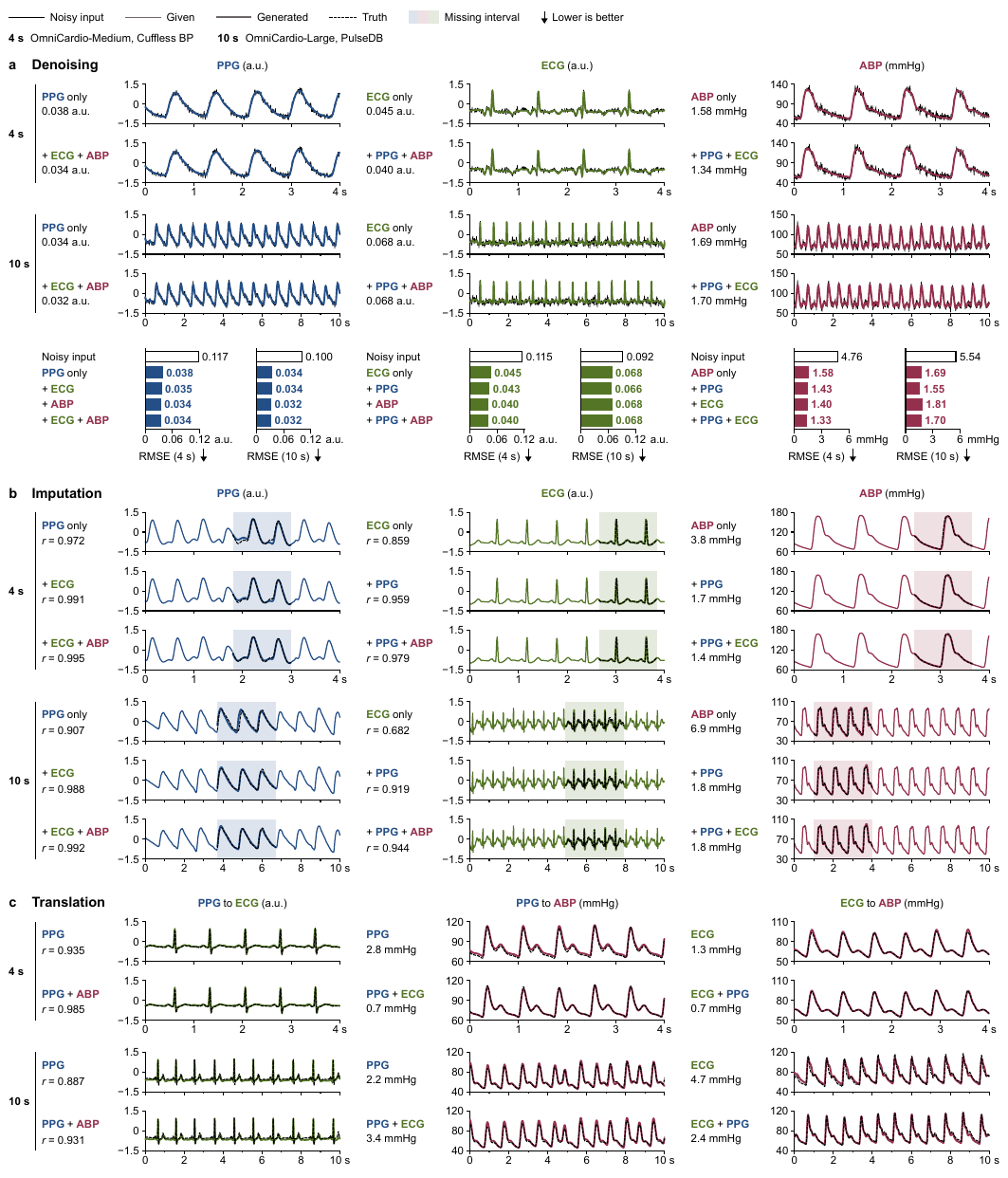}
\caption{\textbf{Denoising, imputation and cross-modal translation with single and multiple input signals.}
OmniCardio-Medium and -Large process 4-s Cuffless BP~\cite{kachuee2015cuffless} and 10-s PulseDB~\cite{wang2023pulsedb} segments, respectively, using greedy decoding. Within each panel and column, examples at each recording length show the same segment across input combinations. Generated waveforms are shown in colour.
\textbf{a}, Denoising of waveforms corrupted by Gaussian noise at a signal-to-noise ratio of 15~dB. The upper plots overlay denoised waveforms on noisy inputs (black). The lower plots show mean RMSE relative to clean recordings across 20,000 test segments per dataset for noisy inputs (open bars) and denoised waveforms (filled bars).
\textbf{b}, Imputation with recorded waveforms (black) overlaid within the missing interval (shaded, 30\% of each segment). Pearson's $r$ for PPG and ECG and RMSE for ABP are evaluated at zero lag within the gap.
\textbf{c}, Cross-modal translation with recorded waveforms (black) overlaid without temporal alignment. Maximum $r$ for ECG and minimum RMSE for ABP are computed over the full segment across time shifts of $\pm80$~ms. a.u., arbitrary units.
}
\label{fig:appx-generation}
\end{figure}

\begin{figure}[!htp]
\centering
\figorbox{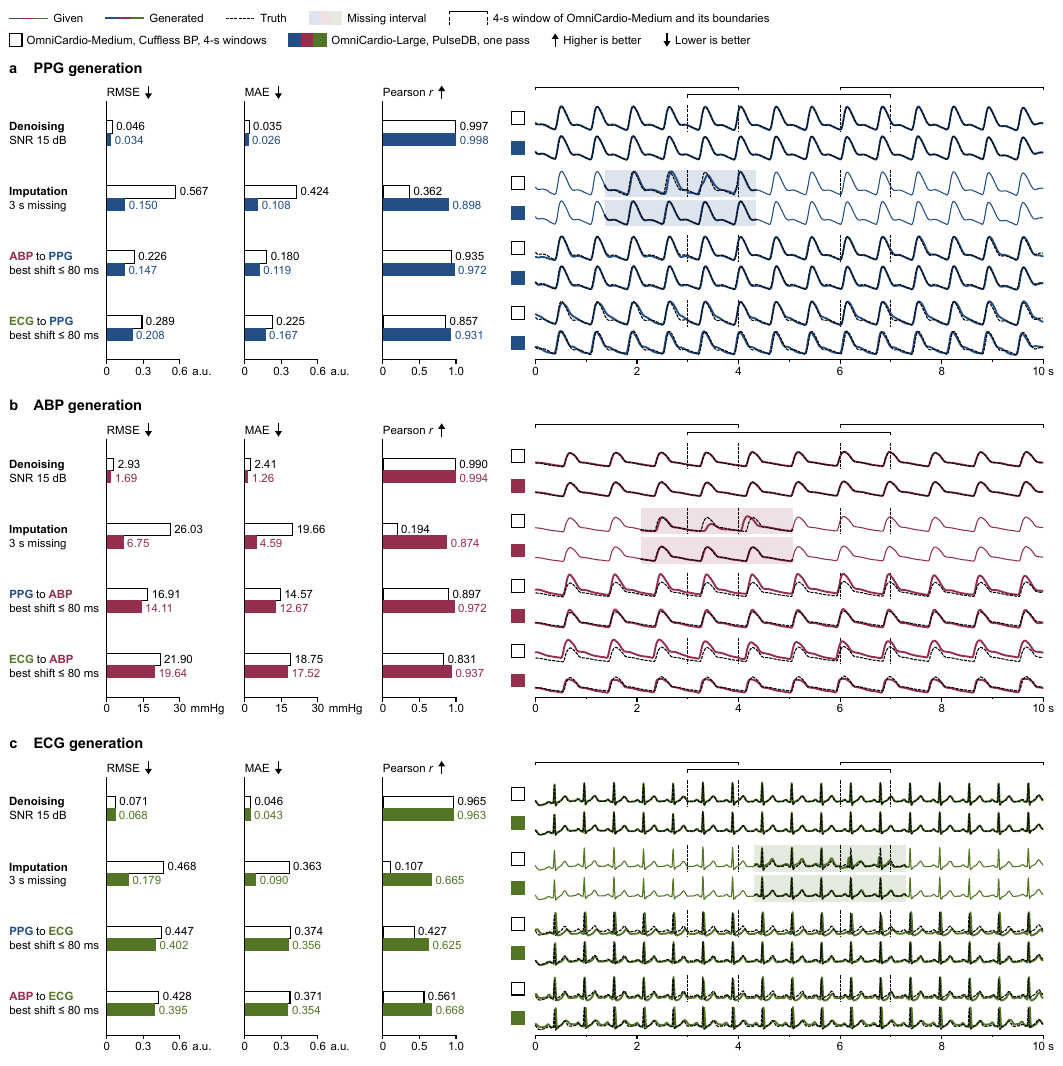}
\caption{\textbf{Waveform fidelity of OmniCardio-Medium and -Large on 10-s PulseDB segments.}
Both models use greedy decoding on the same 20,000 test segments from PulseDB~\cite{wang2023pulsedb}. OmniCardio-Medium processes three 4-s windows starting at 0, 3 and 6~s (brackets and vertical dashed lines), averaging predictions where windows overlap. OmniCardio-Large processes each 10-s segment as a single sequence.
\textbf{a--c}, Generation of PPG (\textbf{a}), ABP (\textbf{b}) and ECG (\textbf{c}) across 12 single-input settings comprising denoising at a signal-to-noise ratio (SNR) of 15~dB, imputation of a randomly positioned 3-s gap (shaded) and cross-modal translation from either complementary signal.
Left, mean root mean squared error (RMSE), mean absolute error (MAE) and Pearson's $r$ for OmniCardio-Medium (open bars) and -Large (filled bars). We evaluate denoising over the full segment and imputation within the gap, both at zero lag. For translation, minimum RMSE, minimum MAE and maximum $r$ are determined independently for each segment over time shifts of $\pm80$~ms.
Right, generated (thick coloured lines) and recorded (black dashed lines) waveforms overlaid without temporal alignment. Thin coloured lines show the observed portions of incomplete signals. Examples within each panel share the same recording and amplitude scale. a.u., arbitrary units.
}
\label{fig:appx-medium-large-10s}
\end{figure}

\begin{figure}[!htp]
\centering
\figorbox{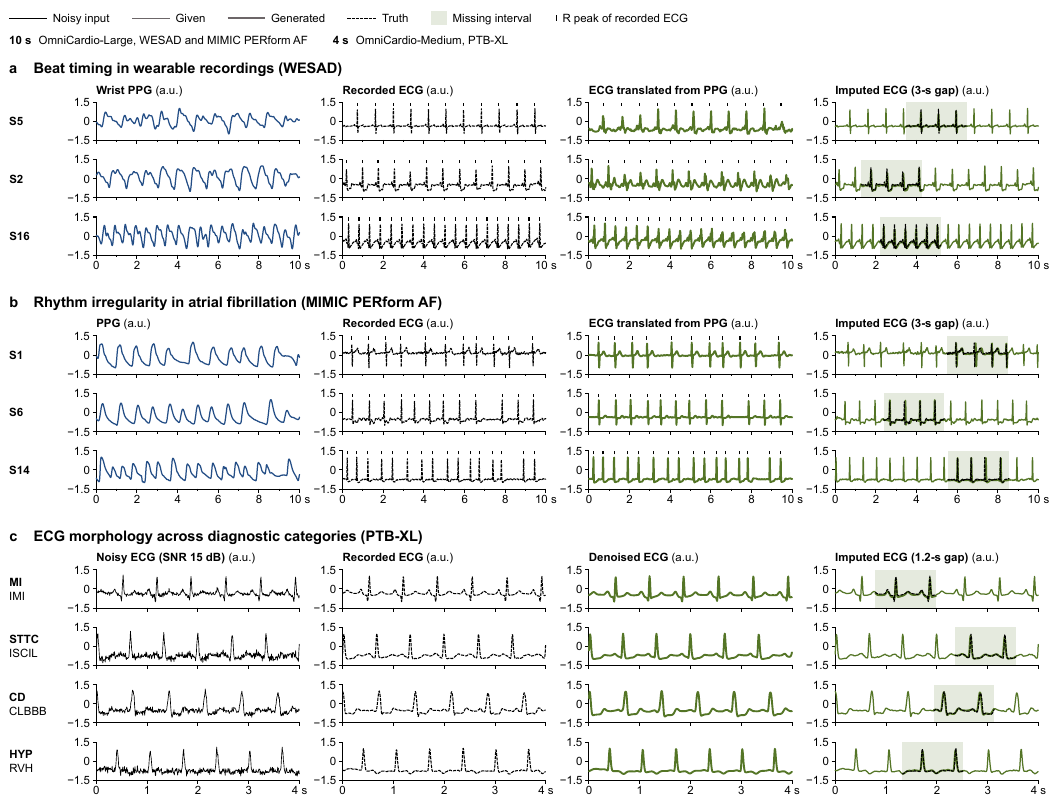}
\caption{\textbf{Beat timing, rhythm irregularity and morphology in generated ECG.}
From left to right, columns show the input signal, recorded ECG (black dashed line), translated (\textbf{a,b}) or denoised (\textbf{c}) ECG and imputed ECG. The last column overlays generated (green line) and recorded (black dashed line) waveforms within the missing interval (shaded, 30\% of each segment).
\textbf{a}, Beat timing in wearable recordings from WESAD~\cite{schmidt2018wesad}.
\textbf{b}, Rhythm irregularity in three patients with AF on MIMIC PERform AF~\cite{charlton2022beats}. Imputation examples use a different segment from the same patient. In \textbf{a,b}, OmniCardio-Large processes 10-s segments and ticks mark R peaks in the recorded ECG.
\textbf{c}, Lead II morphology across four diagnostic categories on PTB-XL~\cite{wagner2020ptbxl}. Diagnostic labels refer to the twelve-lead recording. OmniCardio-Medium processes 4-s segments with Gaussian noise at a signal-to-noise ratio (SNR) of 15~dB or a 1.2-s gap. IMI, inferior myocardial infarction. ISCIL, ischaemic ST/T changes in inferolateral leads. CLBBB, complete left bundle branch block. RVH, right ventricular hypertrophy.
We use pointwise means of 50 independent samples in \textbf{a,c} and greedy decoding in \textbf{b}. Recorded, translated and denoised waveforms are normalized independently and shown without temporal alignment. a.u., arbitrary units.
}
\label{fig:appx-downstream}
\end{figure}

\begin{figure}[!htp]
\centering
\figorbox{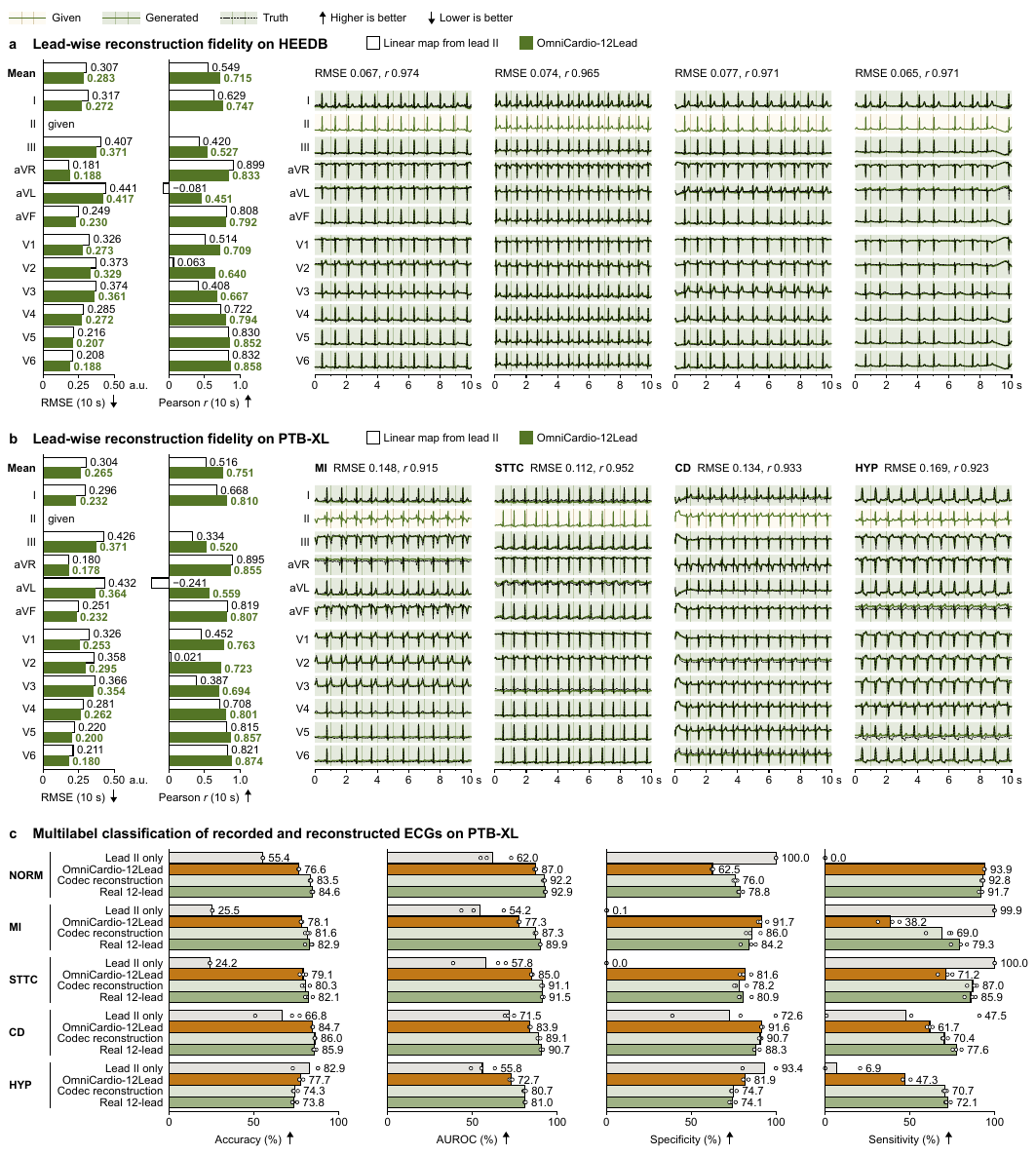}
\caption{\textbf{Twelve-lead ECG reconstruction from lead II and diagnostic performance.}
\textbf{a,b}, Reconstruction on HEEDB~\cite{koscova2026heedb} (\textbf{a}, 308,198 recordings from 75,380 patients) and PTB-XL~\cite{wagner2020ptbxl} (\textbf{b}, 2,158 recordings from 1,877 patients). Bars show mean RMSE and Pearson's $r$ at zero lag for OmniCardio-12Lead (filled) and lead-specific linear regression (open). We show examples selected for high reconstruction fidelity, spanning four diagnostic categories in \textbf{b}. Generated (green) and recorded (black dashed) waveforms are overlaid with each lead scaled independently. Lead II is the input (Given). Scores above each example are averaged across the eleven generated leads.
\textbf{c}, Multilabel classification on PTB-XL. Bars show means across independently trained ResNet-18 classifiers~\cite{he2016deep} (dots) held fixed throughout evaluation. From top to bottom, inputs are lead II alone, ECG reconstructed from lead II by OmniCardio-12Lead, CardioCodec reconstructions of recorded ECG and complete twelve-lead recordings. All inputs retain the recorded lead II.
NORM, normal ECG. MI, myocardial infarction. STTC, ST/T changes. CD, conduction disturbances. HYP, hypertrophy. AUROC, area under the receiver operating characteristic curve. a.u., arbitrary units.
}
\label{fig:appx-12lead}
\end{figure}

\begin{figure}[!htp]
\centering
\figorbox{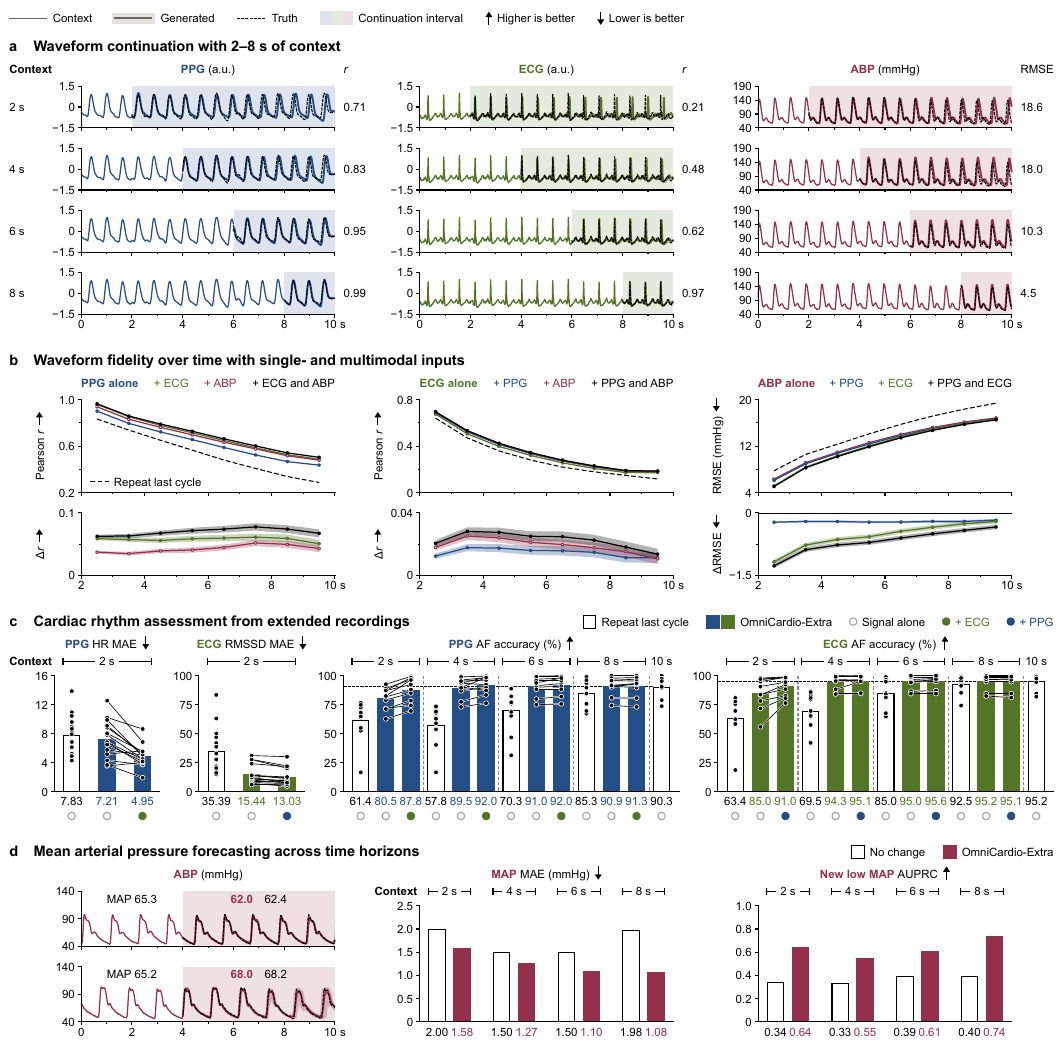}
\caption{\textbf{Waveform continuation across context lengths and input modalities.}
OmniCardio-Extra completes 10-s segments given 2, 4, 6 or 8~s of context.
\textbf{a}, Greedy continuation of PPG, ECG and ABP from the same PulseDB~\cite{wang2023pulsedb} segment. Thin coloured lines show the context, with generated (thick coloured lines) and recorded (black dashed lines) waveforms overlaid in the shaded interval.
\textbf{b}, Second-by-second fidelity following 2~s of context, averaged across 20,000 PulseDB segments (top), and paired differences relative to single-input continuation (bottom). Additional signals are likewise limited to the first 2~s. Bands indicate 95\% confidence intervals. In \textbf{a,b}, we report zero-lag Pearson's $r$ for PPG and ECG and RMSE for ABP.
\textbf{c}, Mean absolute error (MAE) in HR (beats per minute) and RMSSD (ms) with 2~s of context on WESAD~\cite{schmidt2018wesad} (left, 716 two-minute blocks from 15 participants) and AF detection accuracy on MIMIC PERform AF~\cite{charlton2022beats} (right, 2,289 segments, tenfold patient-level cross-validation). Dots represent individual participants or folds, and lines connect paired results. Open and filled circles below the bars denote single and multimodal inputs, respectively. Dashed lines indicate AF detection accuracy on complete recordings.
\textbf{d}, Mean arterial pressure (MAP) forecasting on VitalDB~\cite{wang2023pulsedb,lee2022vitaldb} (20,000 segments from 2,681 surgical patients). Left, two examples with mean forecasts (red) and 5th--95th percentiles (bands) from 4~s of ABP, overlaid with recorded waveforms (black dashed lines). Numbers give the MAP of the context, the forecast (red) and the recording. Middle, MAE of the forecast MAP. Right, area under the precision--recall curve (AUPRC) for predicting new low MAP (context MAP $\geq65$~mmHg and future MAP $<65$~mmHg). The no-change baseline carries the context MAP forward.
In \textbf{b--d}, OmniCardio-Extra generates 50 independent continuations per segment and input condition. In \textbf{c,d}, we aggregate estimates from individual continuations. a.u., arbitrary units.
}
\label{fig:appx-continuation}
\end{figure}

\begingroup
\setlength{\parindent}{0pt}
\setlength{\parskip}{0pt}
\noindent\textbf{Contents}\par\smallskip

Supplementary Fig.~\ref{fig:appx-codec}. CardioCodec reconstruction fidelity across datasets and segment lengths.

Supplementary Fig.~\ref{fig:appx-generation}. Denoising, imputation and cross-modal translation with single and multiple input signals.

Supplementary Fig.~\ref{fig:appx-medium-large-10s}. Waveform fidelity of OmniCardio-Medium and -Large on 10-s PulseDB segments.

Supplementary Fig.~\ref{fig:appx-downstream}. Beat timing, rhythm irregularity and morphology in generated ECG.

Supplementary Fig.~\ref{fig:appx-12lead}. Twelve-lead ECG reconstruction from lead II and diagnostic performance.

Supplementary Fig.~\ref{fig:appx-continuation}. Waveform continuation across context lengths and input modalities.

Supplementary Table~\ref{tab:cuffless4s-1-cond}. Cardiovascular waveform generation from a single input signal on Cuffless BP.

Supplementary Table~\ref{tab:cuffless4s-2-cond}. Cardiovascular waveform generation from two input signals on Cuffless BP.

Supplementary Table~\ref{tab:cuffless4s-3-cond}. Cardiovascular waveform restoration from three input signals on Cuffless BP.

Supplementary Table~\ref{tab:training-setup}. Architecture and training of the OmniCardio models.

Supplementary Table~\ref{tab:efficiency}. Computational efficiency and waveform fidelity.

\endgroup

\begin{table*}[!htp]
\centering
\caption{\textbf{Cardiovascular waveform generation from a single input signal on Cuffless BP.}
The 12 settings comprise three denoising tasks, three imputation tasks and all six directions of cross-modal translation.
The suffixes -N and -I denote additive Gaussian noise (15~dB signal-to-noise ratio) and a contiguous gap covering 30\% of the segment, respectively.
We evaluate the complete generated waveform over each 4-s segment, including both masked and unmasked intervals for imputation, and average scores across 20,000 test segments per setting.
RMSE, root mean squared error. MAE, mean absolute error. Amplitude errors are in normalized units for PPG and ECG and in mmHg for ABP.
}
\label{tab:cuffless4s-1-cond}
\setlength{\tabcolsep}{3.5pt}
\renewcommand{\arraystretch}{1.25}
\resizebox{\linewidth}{!}{%
\begin{tabular}{@{}clc*{6}{w{c}{5.9em}}@{}}
\toprule
Task & Method & Input signals
& RMSE $\downarrow$ & Min RMSE $\downarrow$
& MAE $\downarrow$ & Min MAE $\downarrow$
& Pearson's $r$ $\uparrow$ & Max $r$ $\uparrow$ \\
\midrule

\multirow{3}{*}{\shortstack{PPG\\denoising}}
& UniCardio~\cite{chen2026unicardio} & PPG-N & 0.0380 & 0.0380 & 0.0288 & 0.0288 & 0.9980 & 0.9980 \\
& OmniCardio-Small & PPG-N & 0.0409 & 0.0409 & 0.0310 & 0.0310 & 0.9977 & 0.9977 \\
& OmniCardio-Medium & PPG-N & 0.0390 & 0.0390 & 0.0294 & 0.0294 & 0.9978 & 0.9978 \\
\midrule

\multirow{3}{*}{\shortstack{PPG\\imputation}}
& UniCardio~\cite{chen2026unicardio} & PPG-I & 0.0932 & 0.0891 & 0.0531 & 0.0529 & 0.9798 & 0.9816 \\
& OmniCardio-Small & PPG-I & 0.0608 & 0.0586 & 0.0343 & 0.0343 & 0.9884 & 0.9894 \\
& OmniCardio-Medium & PPG-I & 0.0529 & 0.0515 & 0.0307 & 0.0306 & 0.9908 & 0.9915 \\
\midrule

\multirow{3}{*}{\shortstack{ABP-to-PPG\\translation}}
& UniCardio~\cite{chen2026unicardio} & ABP & 0.1844 & 0.1208 & 0.1408 & 0.0932 & 0.9411 & 0.9768 \\
& OmniCardio-Small & ABP & 0.1507 & 0.0981 & 0.1138 & 0.0744 & 0.9604 & 0.9838 \\
& OmniCardio-Medium & ABP & 0.1268 & 0.0850 & 0.0949 & 0.0640 & 0.9710 & 0.9863 \\
\midrule

\multirow{3}{*}{\shortstack{ECG-to-PPG\\translation}}
& UniCardio~\cite{chen2026unicardio} & ECG & 0.2254 & 0.1620 & 0.1685 & 0.1213 & 0.9125 & 0.9548 \\
& OmniCardio-Small & ECG & 0.1758 & 0.1260 & 0.1295 & 0.0922 & 0.9435 & 0.9691 \\
& OmniCardio-Medium & ECG & 0.1428 & 0.1037 & 0.1053 & 0.0764 & 0.9616 & 0.9773 \\
\midrule

\multirow{3}{*}{\shortstack{ECG\\denoising}}
& UniCardio~\cite{chen2026unicardio} & ECG-N & 0.0386 & 0.0386 & 0.0272 & 0.0272 & 0.9922 & 0.9922 \\
& OmniCardio-Small & ECG-N & 0.0504 & 0.0504 & 0.0318 & 0.0318 & 0.9852 & 0.9852 \\
& OmniCardio-Medium & ECG-N & 0.0488 & 0.0488 & 0.0303 & 0.0303 & 0.9861 & 0.9862 \\
\midrule

\multirow{3}{*}{\shortstack{ECG\\imputation}}
& UniCardio~\cite{chen2026unicardio} & ECG-I & 0.1694 & 0.1639 & 0.0671 & 0.0654 & 0.8287 & 0.8392 \\
& OmniCardio-Small & ECG-I & 0.0996 & 0.0985 & 0.0393 & 0.0393 & 0.9251 & 0.9272 \\
& OmniCardio-Medium & ECG-I & 0.0789 & 0.0785 & 0.0339 & 0.0339 & 0.9504 & 0.9512 \\
\midrule

\multirow{3}{*}{\shortstack{PPG-to-ECG\\translation}}
& UniCardio~\cite{chen2026unicardio} & PPG & 0.3226 & 0.2078 & 0.1838 & 0.1345 & 0.4040 & 0.7507 \\
& OmniCardio-Small & PPG & 0.2785 & 0.1730 & 0.1518 & 0.1078 & 0.5270 & 0.8136 \\
& OmniCardio-Medium & PPG & 0.2384 & 0.1393 & 0.1218 & 0.0809 & 0.6344 & 0.8680 \\
\midrule

\multirow{3}{*}{\shortstack{ABP-to-ECG\\translation}}
& UniCardio~\cite{chen2026unicardio} & ABP & 0.2000 & 0.1425 & 0.1134 & 0.0904 & 0.7197 & 0.8649 \\
& OmniCardio-Small & ABP & 0.1627 & 0.1167 & 0.0881 & 0.0701 & 0.7942 & 0.9020 \\
& OmniCardio-Medium & ABP & 0.1078 & 0.0896 & 0.0576 & 0.0506 & 0.8996 & 0.9388 \\
\midrule

\multirow{3}{*}{\shortstack{ABP\\denoising}}
& UniCardio~\cite{chen2026unicardio} & ABP-N & 1.3749 & 1.3738 & 1.0376 & 1.0368 & 0.9974 & 0.9974 \\
& OmniCardio-Small & ABP-N & 1.7017 & 1.6972 & 1.2600 & 1.2562 & 0.9965 & 0.9966 \\
& OmniCardio-Medium & ABP-N & 1.5771 & 1.5736 & 1.1582 & 1.1553 & 0.9968 & 0.9969 \\
\midrule

\multirow{3}{*}{\shortstack{ABP\\imputation}}
& UniCardio~\cite{chen2026unicardio} & ABP-I & 3.7911 & 3.6445 & 1.8417 & 1.8345 & 0.9729 & 0.9749 \\
& OmniCardio-Small & ABP-I & 2.7743 & 2.6920 & 1.4893 & 1.4858 & 0.9827 & 0.9838 \\
& OmniCardio-Medium & ABP-I & 2.3940 & 2.3417 & 1.3012 & 1.2993 & 0.9855 & 0.9862 \\
\midrule

\multirow{3}{*}{\shortstack{PPG-to-ABP\\translation}}
& UniCardio~\cite{chen2026unicardio} & PPG & 13.5971 & 11.9429 & 11.2591 & 10.2517 & 0.9156 & 0.9732 \\
& OmniCardio-Small & PPG & 10.1754 & 8.7235 & 8.2622 & 7.3862 & 0.9416 & 0.9797 \\
& OmniCardio-Medium & PPG & 7.7187 & 6.2578 & 6.0738 & 5.2061 & 0.9554 & 0.9838 \\
\midrule

\multirow{3}{*}{\shortstack{ECG-to-ABP\\translation}}
& UniCardio~\cite{chen2026unicardio} & ECG & 10.4708 & 9.7144 & 8.6936 & 8.2553 & 0.9467 & 0.9706 \\
& OmniCardio-Small & ECG & 7.0302 & 6.5298 & 5.7065 & 5.4224 & 0.9643 & 0.9769 \\
& OmniCardio-Medium & ECG & 4.9114 & 4.6601 & 3.9579 & 3.8064 & 0.9783 & 0.9842 \\
\bottomrule
\end{tabular}%
}
\end{table*}

\clearpage

\begin{table*}[!htp]
\centering
\caption{\textbf{Cardiovascular waveform generation from two input signals on Cuffless BP.}
In six denoising and six imputation settings, the model restores a degraded signal using one complementary signal.
In the three cross-modal translation settings, the model generates the remaining signal from both inputs.
The suffix -M denotes multimodal conditioning without further training.
We use the same 20,000 test segments and full-segment evaluation as in Supplementary Table~\ref{tab:cuffless4s-1-cond}.
}
\label{tab:cuffless4s-2-cond}
\setlength{\tabcolsep}{3.5pt}
\renewcommand{\arraystretch}{1.25}
\resizebox{\linewidth}{!}{%
\begin{tabular}{@{}clc*{6}{w{c}{5.9em}}@{}}
\toprule
Task & Method & Input signals
& RMSE $\downarrow$ & Min RMSE $\downarrow$
& MAE $\downarrow$ & Min MAE $\downarrow$
& Pearson's $r$ $\uparrow$ & Max $r$ $\uparrow$ \\
\midrule

\multirow{3}{*}{\shortstack{PPG\\denoising}}
& UniCardio-M~\cite{chen2026unicardio} & PPG-N, ABP & 0.0338 & 0.0338 & 0.0256 & 0.0256 & 0.9983 & 0.9983 \\
& OmniCardio-Small-M & PPG-N, ABP & 0.0374 & 0.0373 & 0.0281 & 0.0281 & 0.9980 & 0.9980 \\
& OmniCardio-Medium-M & PPG-N, ABP & 0.0348 & 0.0348 & 0.0260 & 0.0260 & 0.9982 & 0.9982 \\
\midrule

\multirow{3}{*}{\shortstack{PPG\\denoising}}
& UniCardio-M~\cite{chen2026unicardio} & PPG-N, ECG & 0.0364 & 0.0363 & 0.0276 & 0.0276 & 0.9981 & 0.9981 \\
& OmniCardio-Small-M & PPG-N, ECG & 0.0390 & 0.0390 & 0.0295 & 0.0295 & 0.9978 & 0.9979 \\
& OmniCardio-Medium-M & PPG-N, ECG & 0.0362 & 0.0362 & 0.0272 & 0.0272 & 0.9981 & 0.9981 \\
\midrule

\multirow{3}{*}{\shortstack{PPG\\imputation}}
& UniCardio-M~\cite{chen2026unicardio} & PPG-I, ABP & 0.0429 & 0.0427 & 0.0308 & 0.0307 & 0.9965 & 0.9966 \\
& OmniCardio-Small-M & PPG-I, ABP & 0.0333 & 0.0331 & 0.0225 & 0.0225 & 0.9975 & 0.9976 \\
& OmniCardio-Medium-M & PPG-I, ABP & 0.0307 & 0.0305 & 0.0208 & 0.0208 & 0.9979 & 0.9980 \\
\midrule

\multirow{3}{*}{\shortstack{PPG\\imputation}}
& UniCardio-M~\cite{chen2026unicardio} & PPG-I, ECG & 0.0542 & 0.0536 & 0.0368 & 0.0367 & 0.9934 & 0.9936 \\
& OmniCardio-Small-M & PPG-I, ECG & 0.0401 & 0.0398 & 0.0257 & 0.0257 & 0.9954 & 0.9955 \\
& OmniCardio-Medium-M & PPG-I, ECG & 0.0347 & 0.0345 & 0.0229 & 0.0229 & 0.9969 & 0.9970 \\
\midrule

\multirow{3}{*}{\shortstack{Translation\\to PPG}}
& UniCardio-M~\cite{chen2026unicardio} & ABP, ECG & 0.1697 & 0.1143 & 0.1292 & 0.0878 & 0.9515 & 0.9797 \\
& OmniCardio-Small-M & ABP, ECG & 0.1369 & 0.0925 & 0.1030 & 0.0698 & 0.9677 & 0.9855 \\
& OmniCardio-Medium-M & ABP, ECG & 0.1181 & 0.0808 & 0.0880 & 0.0606 & 0.9759 & 0.9883 \\
\midrule

\multirow{3}{*}{\shortstack{ECG\\denoising}}
& UniCardio-M~\cite{chen2026unicardio} & PPG, ECG-N & 0.0367 & 0.0367 & 0.0258 & 0.0258 & 0.9930 & 0.9930 \\
& OmniCardio-Small-M & PPG, ECG-N & 0.0485 & 0.0485 & 0.0305 & 0.0305 & 0.9861 & 0.9861 \\
& OmniCardio-Medium-M & PPG, ECG-N & 0.0457 & 0.0457 & 0.0284 & 0.0284 & 0.9881 & 0.9881 \\
\midrule

\multirow{3}{*}{\shortstack{ECG\\denoising}}
& UniCardio-M~\cite{chen2026unicardio} & ABP, ECG-N & 0.0345 & 0.0345 & 0.0243 & 0.0243 & 0.9937 & 0.9937 \\
& OmniCardio-Small-M & ABP, ECG-N & 0.0465 & 0.0465 & 0.0291 & 0.0291 & 0.9871 & 0.9871 \\
& OmniCardio-Medium-M & ABP, ECG-N & 0.0431 & 0.0431 & 0.0269 & 0.0269 & 0.9893 & 0.9893 \\
\midrule

\multirow{3}{*}{\shortstack{ECG\\imputation}}
& UniCardio-M~\cite{chen2026unicardio} & PPG, ECG-I & 0.0699 & 0.0694 & 0.0330 & 0.0329 & 0.9656 & 0.9665 \\
& OmniCardio-Small-M & PPG, ECG-I & 0.0581 & 0.0579 & 0.0286 & 0.0286 & 0.9746 & 0.9750 \\
& OmniCardio-Medium-M & PPG, ECG-I & 0.0509 & 0.0507 & 0.0267 & 0.0267 & 0.9810 & 0.9813 \\
\midrule

\multirow{3}{*}{\shortstack{ECG\\imputation}}
& UniCardio-M~\cite{chen2026unicardio} & ABP, ECG-I & 0.0470 & 0.0469 & 0.0259 & 0.0259 & 0.9840 & 0.9842 \\
& OmniCardio-Small-M & ABP, ECG-I & 0.0465 & 0.0465 & 0.0257 & 0.0257 & 0.9842 & 0.9842 \\
& OmniCardio-Medium-M & ABP, ECG-I & 0.0421 & 0.0420 & 0.0244 & 0.0244 & 0.9877 & 0.9878 \\
\midrule

\multirow{3}{*}{\shortstack{Translation\\to ECG}}
& UniCardio-M~\cite{chen2026unicardio} & PPG, ABP & 0.1933 & 0.1373 & 0.1092 & 0.0872 & 0.7341 & 0.8743 \\
& OmniCardio-Small-M & PPG, ABP & 0.1581 & 0.1140 & 0.0854 & 0.0681 & 0.8047 & 0.9067 \\
& OmniCardio-Medium-M & PPG, ABP & 0.1049 & 0.0876 & 0.0559 & 0.0492 & 0.9050 & 0.9415 \\
\midrule

\multirow{3}{*}{\shortstack{ABP\\denoising}}
& UniCardio-M~\cite{chen2026unicardio} & PPG, ABP-N & 1.2056 & 1.2044 & 0.9175 & 0.9167 & 0.9981 & 0.9981 \\
& OmniCardio-Small-M & PPG, ABP-N & 1.5716 & 1.5661 & 1.1663 & 1.1621 & 0.9972 & 0.9973 \\
& OmniCardio-Medium-M & PPG, ABP-N & 1.4298 & 1.4255 & 1.0493 & 1.0458 & 0.9975 & 0.9976 \\
\midrule

\multirow{3}{*}{\shortstack{ABP\\denoising}}
& UniCardio-M~\cite{chen2026unicardio} & ABP-N, ECG & 1.2428 & 1.2418 & 0.9464 & 0.9457 & 0.9979 & 0.9980 \\
& OmniCardio-Small-M & ABP-N, ECG & 1.5686 & 1.5634 & 1.1660 & 1.1623 & 0.9973 & 0.9973 \\
& OmniCardio-Medium-M & ABP-N, ECG & 1.4016 & 1.3987 & 1.0327 & 1.0305 & 0.9976 & 0.9977 \\
\midrule

\multirow{3}{*}{\shortstack{ABP\\imputation}}
& UniCardio-M~\cite{chen2026unicardio} & PPG, ABP-I & 1.4904 & 1.4756 & 0.9770 & 0.9756 & 0.9959 & 0.9961 \\
& OmniCardio-Small-M & PPG, ABP-I & 1.4949 & 1.4873 & 0.9910 & 0.9902 & 0.9964 & 0.9965 \\
& OmniCardio-Medium-M & PPG, ABP-I & 1.3379 & 1.3321 & 0.8893 & 0.8886 & 0.9969 & 0.9970 \\
\midrule

\multirow{3}{*}{\shortstack{ABP\\imputation}}
& UniCardio-M~\cite{chen2026unicardio} & ABP-I, ECG & 1.6673 & 1.6575 & 1.0833 & 1.0827 & 0.9950 & 0.9951 \\
& OmniCardio-Small-M & ABP-I, ECG & 1.5713 & 1.5673 & 1.0345 & 1.0338 & 0.9959 & 0.9959 \\
& OmniCardio-Medium-M & ABP-I, ECG & 1.3343 & 1.3313 & 0.8961 & 0.8956 & 0.9970 & 0.9970 \\
\midrule

\multirow{3}{*}{\shortstack{Translation\\to ABP}}
& UniCardio-M~\cite{chen2026unicardio} & PPG, ECG & 8.2770 & 7.5869 & 6.9757 & 6.5715 & 0.9690 & 0.9866 \\
& OmniCardio-Small-M & PPG, ECG & 5.7743 & 5.2917 & 4.7409 & 4.4576 & 0.9780 & 0.9883 \\
& OmniCardio-Medium-M & PPG, ECG & 4.0264 & 3.7831 & 3.2716 & 3.1227 & 0.9862 & 0.9910 \\
\bottomrule
\end{tabular}%
}
\end{table*}

\clearpage

\begin{table*}[!htp]
\centering
\caption{\textbf{Cardiovascular waveform restoration from three input signals on Cuffless BP.}
In each of the six settings, the model denoises or imputes one signal using both complementary signals.
The suffix -M denotes multimodal conditioning without further training.
We use the same 20,000 test segments and full-segment evaluation as in Supplementary Table~\ref{tab:cuffless4s-1-cond}.
}
\label{tab:cuffless4s-3-cond}
\setlength{\tabcolsep}{3.5pt}
\renewcommand{\arraystretch}{1.25}
\resizebox{\linewidth}{!}{%
\begin{tabular}{@{}clc*{6}{w{c}{5.9em}}@{}}
\toprule
Task & Method & Input signals
& RMSE $\downarrow$ & Min RMSE $\downarrow$
& MAE $\downarrow$ & Min MAE $\downarrow$
& Pearson's $r$ $\uparrow$ & Max $r$ $\uparrow$ \\
\midrule

\multirow{3}{*}{\shortstack{PPG\\denoising}}
& UniCardio-M~\cite{chen2026unicardio} & PPG-N, ABP, ECG & 0.0336 & 0.0336 & 0.0254 & 0.0254 & 0.9984 & 0.9984 \\
& OmniCardio-Small-M & PPG-N, ABP, ECG & 0.0371 & 0.0371 & 0.0279 & 0.0279 & 0.9980 & 0.9980 \\
& OmniCardio-Medium-M & PPG-N, ABP, ECG & 0.0345 & 0.0345 & 0.0258 & 0.0258 & 0.9982 & 0.9982 \\
\midrule

\multirow{3}{*}{\shortstack{PPG\\imputation}}
& UniCardio-M~\cite{chen2026unicardio} & PPG-I, ABP, ECG & 0.0427 & 0.0425 & 0.0307 & 0.0306 & 0.9965 & 0.9966 \\
& OmniCardio-Small-M & PPG-I, ABP, ECG & 0.0331 & 0.0329 & 0.0223 & 0.0223 & 0.9976 & 0.9976 \\
& OmniCardio-Medium-M & PPG-I, ABP, ECG & 0.0307 & 0.0306 & 0.0208 & 0.0208 & 0.9979 & 0.9980 \\
\midrule

\multirow{3}{*}{\shortstack{ECG\\denoising}}
& UniCardio-M~\cite{chen2026unicardio} & PPG, ABP, ECG-N & 0.0342 & 0.0342 & 0.0241 & 0.0241 & 0.9938 & 0.9938 \\
& OmniCardio-Small-M & PPG, ABP, ECG-N & 0.0463 & 0.0463 & 0.0290 & 0.0290 & 0.9872 & 0.9872 \\
& OmniCardio-Medium-M & PPG, ABP, ECG-N & 0.0428 & 0.0428 & 0.0267 & 0.0267 & 0.9894 & 0.9894 \\
\midrule

\multirow{3}{*}{\shortstack{ECG\\imputation}}
& UniCardio-M~\cite{chen2026unicardio} & PPG, ABP, ECG-I & 0.0468 & 0.0468 & 0.0259 & 0.0259 & 0.9842 & 0.9844 \\
& OmniCardio-Small-M & PPG, ABP, ECG-I & 0.0459 & 0.0459 & 0.0256 & 0.0255 & 0.9848 & 0.9849 \\
& OmniCardio-Medium-M & PPG, ABP, ECG-I & 0.0416 & 0.0415 & 0.0242 & 0.0242 & 0.9880 & 0.9881 \\
\midrule

\multirow{3}{*}{\shortstack{ABP\\denoising}}
& UniCardio-M~\cite{chen2026unicardio} & PPG, ABP-N, ECG & 1.1304 & 1.1295 & 0.8626 & 0.8621 & 0.9983 & 0.9983 \\
& OmniCardio-Small-M & PPG, ABP-N, ECG & 1.4907 & 1.4865 & 1.1077 & 1.1044 & 0.9976 & 0.9976 \\
& OmniCardio-Medium-M & PPG, ABP-N, ECG & 1.3360 & 1.3336 & 0.9865 & 0.9846 & 0.9979 & 0.9979 \\
\midrule

\multirow{3}{*}{\shortstack{ABP\\imputation}}
& UniCardio-M~\cite{chen2026unicardio} & PPG, ABP-I, ECG & 1.2553 & 1.2490 & 0.8770 & 0.8767 & 0.9975 & 0.9975 \\
& OmniCardio-Small-M & PPG, ABP-I, ECG & 1.3573 & 1.3548 & 0.9341 & 0.9334 & 0.9974 & 0.9975 \\
& OmniCardio-Medium-M & PPG, ABP-I, ECG & 1.2042 & 1.2021 & 0.8327 & 0.8323 & 0.9978 & 0.9979 \\
\bottomrule
\end{tabular}%
}
\end{table*}

\begin{table*}[!htp]
\centering
\caption{\textbf{Architecture and training of the OmniCardio models.}
OmniCardio-Small and -Medium use separately trained codecs with identical settings.
OmniCardio-Extra and -12Lead are obtained by post-training separate copies of OmniCardio-Large with its codec frozen.
We train each codec on eight GPUs in FP32 without gradient clipping and retain the final checkpoint.
All models use AdamW ($\beta_1=0.9$, $\beta_2=0.999$, $\epsilon=10^{-8}$) and a random seed of 42.
We update cosine learning rate schedules once per epoch without warm-up.
The four validation settings for OmniCardio-Extra correspond to context lengths of 2, 4, 6 and 8~s.
For OmniCardio-12Lead, the two learning rates apply to the 37.90 million pretrained and 2.99 million new parameters, respectively.
Hardware, precision and elapsed training time (including validation) refer to the runs used to obtain each CardioLM model.
EMA, exponential moving average.
}
\label{tab:training-setup}
\setlength{\tabcolsep}{3.5pt}
\renewcommand{\arraystretch}{1.25}
\resizebox{\linewidth}{!}{%
\begin{tabular}{@{}cl*{5}{w{c}{9.2em}}@{}}
\toprule
Component & Setting
& OmniCardio-Small & OmniCardio-Medium & OmniCardio-Large & OmniCardio-Extra & OmniCardio-12Lead \\
\midrule

\multirow{7}{*}{\shortstack{CardioCodec\\architecture}}
& Input samples / tokens & \multicolumn{2}{c}{500 / 100} & \multicolumn{3}{c}{1,250 / 125} \\
& Encoder kernel sizes & \multicolumn{2}{c}{1, 3, 5, 7, 9, 11} & \multicolumn{3}{c}{1, 3, 5, 7, 9, 11} \\
& Channels per branch & \multicolumn{2}{c}{48} & \multicolumn{3}{c}{48} \\
& Temporal strides & \multicolumn{2}{c}{1, 5} & \multicolumn{3}{c}{2, 5} \\
& Codebooks $\times$ entries & \multicolumn{2}{c}{3 $\times$ 64} & \multicolumn{3}{c}{3 $\times$ 64} \\
& Code dimension & \multicolumn{2}{c}{8} & \multicolumn{3}{c}{8} \\
& Parameters (million) & \multicolumn{2}{c}{3.46} & \multicolumn{3}{c}{3.62} \\
\midrule

\multirow{9}{*}{\shortstack{CardioCodec\\training}}
& Training data & \multicolumn{2}{c}{Cuffless BP} & \multicolumn{3}{c}{PulseDB} \\
& Training waveforms & \multicolumn{2}{c}{796,743} & \multicolumn{3}{c}{9,098,214} \\
& Codebook EMA decay & \multicolumn{2}{c}{0.95} & \multicolumn{3}{c}{0.95} \\
& Loss weights $\lambda_\Delta$, $\beta$ & \multicolumn{2}{c}{0.5, 0.5} & \multicolumn{3}{c}{0.5, 0.5} \\
& Epochs & \multicolumn{2}{c}{200} & \multicolumn{3}{c}{200} \\
& Global batch size & \multicolumn{2}{c}{512} & \multicolumn{3}{c}{512} \\
& Optimizer updates & \multicolumn{2}{c}{311,400} & \multicolumn{3}{c}{3,554,000} \\
& Learning rate (cosine) & \multicolumn{2}{c}{$2\times10^{-4}$ to $10^{-6}$} & \multicolumn{3}{c}{$2\times10^{-4}$ to $10^{-6}$} \\
& Weight decay & \multicolumn{2}{c}{$10^{-6}$} & \multicolumn{3}{c}{$10^{-6}$} \\
\midrule

\multirow{6}{*}{\shortstack{CardioLM\\architecture}}
& Transformer layers & 6 & 7 & 12 & 12 & 12 \\
& Model width & 288 & 512 & 512 & 512 & 512 \\
& Attention heads & 8 & 8 & 8 & 8 & 8 \\
& Dropout & 0.1 & 0.1 & 0.1 & 0.1 & 0.1 \\
& Parameters (million) & 6.03 & 22.14 & 37.90 & 37.90 & 40.89 \\
& Total with codec (million) & 9.49 & 25.60 & 41.53 & 41.53 & 44.52 \\
\midrule

\multirow{5}{*}{\shortstack{CardioLM\\data}}
& Initialization & Random & Random & Random & OmniCardio-Large & OmniCardio-Large \\
& Training data & Cuffless BP & Cuffless BP & PulseDB & PulseDB & HEEDB \\
& Segment length (s) & 4 & 4 & 10 & 10 & 10 \\
& Training segments & 265,581 & 265,581 & 3,032,738 & 3,032,738 & 5,520,491 \\
& Validation segments $\times$ settings & 20,000 $\times$ 33 & 20,000 $\times$ 33 & 20,000 $\times$ 33 & 20,000 $\times$ 4 & 304,158 $\times$ 1 \\
\midrule

\multirow{11}{*}{\shortstack{CardioLM\\optimization}}
& Epochs & 800 & 800 & 100 & 40 & 30 \\
& Epochs per stage & 200/200/200/200 & 200/200/200/200 & 25/25/25/25 & 10/10/10/10 & -- \\
& Global batch size & 256 & 256 & 256 & 512 & 512 \\
& GPUs $\times$ batch per GPU & 8 $\times$ 32 & 8 $\times$ 32 & 8 $\times$ 32 & 4 $\times$ 128 & 4 $\times$ 64 \\
& Gradient accumulation steps & 1 & 1 & 1 & 1 & 2 \\
& Optimizer updates & 830,400 & 830,400 & 1,184,700 & 236,960 & 323,490 \\
& Learning rate & $10^{-4}$ to $10^{-6}$ & $10^{-4}$ to $10^{-6}$ & $10^{-4}$ to $10^{-6}$ & $10^{-4}$ to $10^{-6}$ & $10^{-4}$, $5\times10^{-4}$ \\
& Learning rate schedule & Cosine & Cosine & Cosine & Cosine & Constant \\
& Weight decay & $10^{-5}$ & $10^{-5}$ & $10^{-5}$ & $10^{-5}$ & $10^{-5}$ \\
& Gradient clipping (norm) & None & None & None & None & 1 \\
& Checkpoint & Final epoch & Final epoch & Final epoch & Final epoch & Best validation \\
\midrule

\multirow{3}{*}{\shortstack{CardioLM\\compute}}
& GPU & RTX 4090 & RTX 5090 & RTX 5090 & RTX 5090 & RTX 5090 \\
& Numerical precision & FP32 & FP32 & BF16 & BF16 & BF16 \\
& Training time (h) & 66.6 & 49.9 & 28.2 & 29.2 & 19.5 \\
\bottomrule
\end{tabular}%
}
\end{table*}

\begin{table*}[!htp]
\centering
\caption{\textbf{Computational efficiency and waveform fidelity.}
We benchmark all models on one GeForce RTX 5090 GPU. Speed-ups are relative to UniCardio at the same segment length.
\textbf{a}, Pretraining benchmarks at the indicated precisions with a batch size of 32. We estimate GPU hours from mean epoch times over three epochs per stage. For 10-s recordings, we extrapolate training times from 50,000 shared segments. The 10-s UniCardio configuration serves only as a throughput benchmark, as training did not converge. Loading denotes the fraction of time spent waiting for data. Parameter counts include the frozen codec. Its separate training takes 13.8 (4~s) or 236 (10~s) GPU hours.
\textbf{b}, Single-input inference in FP32. Latency refers to one segment. Batched times are per segment with 160 sequences per call. Memory use is for one sample. KV, key--value. For 10-s inference, UniCardio uses three overlapping 4-s windows.
\textbf{c,d}, Mean scores over 20,000 test segments per dataset and batched times from \textbf{b} with KV caching for OmniCardio. We score imputation within the gap and translation over the full segment without additional filtering. ABP errors are in mmHg.
}
\label{tab:efficiency}
\setlength{\tabcolsep}{3.5pt}
\renewcommand{\arraystretch}{1.03}
\resizebox{\linewidth}{!}{%
\begin{tabular}{@{}clc*{8}{w{c}{6.9em}}@{}}
\toprule
\multicolumn{11}{@{}l}{\textbf{a}\enspace Pretraining} \\
\midrule
Data & Method & Precision
& Params (M) & Epochs & Epoch (min) $\downarrow$
& Segments/s $\uparrow$ & Speed-up $\uparrow$ & Loading (\%)
& Mem. (GiB) $\downarrow$ & GPU hours $\downarrow$ \\
\midrule

\multirow{4}{*}{\shortstack{Cuffless BP\\(4 s)}}
& UniCardio~\cite{chen2026unicardio} & FP32 & 8.12 & 800 & 39.3 & 113 & 1.0 & 0.0 & 6.58 & 524 \\
& OmniCardio-Small & FP32 & 9.49 & 800 & 5.32 & 833 & 7.39 & 33.7 & 2.01 & 70.9 \\
& OmniCardio-Medium & FP32 & 25.60 & 800 & 7.31 & 605 & 5.37 & 25.0 & 4.08 & 97.5 \\
& OmniCardio-Medium & BF16 & 25.60 & 800 & 5.66 & 782 & 6.94 & 32.3 & 2.96 & 75.5 \\
\midrule

\multirow{3}{*}{\shortstack{PulseDB\\(10 s)}}
& UniCardio~\cite{chen2026unicardio} & FP32 & 9.85 & 100 & 2,226 & 22.7 & 1.0 & 0.0 & 16.4 & 3,710 \\
& OmniCardio-Large & FP32 & 41.53 & 100 & 189 & 268 & 11.8 & 11.7 & 8.47 & 314 \\
& OmniCardio-Large & BF16 & 41.53 & 100 & 98.1 & 515 & 22.7 & 21.5 & 6.04 & 163 \\
\midrule
\multicolumn{11}{@{}l}{\textbf{b}\enspace Inference} \\
\midrule
& & & \multicolumn{2}{c}{Latency (ms) $\downarrow$}
& \multicolumn{2}{c}{Batched time (ms) $\downarrow$}
& \multicolumn{2}{c}{Batched speed-up $\uparrow$} & \multicolumn{2}{c}{Memory (GiB) $\downarrow$} \\
\cmidrule(lr){4-5}\cmidrule(lr){6-7}\cmidrule(lr){8-9}\cmidrule(l){10-11}
Data & Method & KV cache
& 1 sample & 50 samples & 1 sample & 50 samples
& 1 sample & 50 samples & 1 segment & Batched \\
\midrule

\multirow{5}{*}{\shortstack{Cuffless BP\\(4 s)}}
& UniCardio~\cite{chen2026unicardio} & -- & 477 & 6,359 & 122 & 6,100 & 1.0 & 1.0 & 0.10 & 6.58 \\
& OmniCardio-Small & No & 294 & 563 & 10.1 & 502 & 12.1 & 12.2 & 0.04 & 0.57 \\
& OmniCardio-Small & Yes & 250 & 282 & 1.77 & 88.9 & 69.0 & 68.6 & 0.04 & 0.69 \\
& OmniCardio-Medium & No & 345 & 1,094 & 22.3 & 1,120 & 5.46 & 5.45 & 0.10 & 0.92 \\
& OmniCardio-Medium & Yes & 295 & 325 & 2.20 & 110 & 55.3 & 55.2 & 0.10 & 1.38 \\
\midrule

\multirow{3}{*}{\shortstack{PulseDB\\(10 s)}}
& UniCardio~\cite{chen2026unicardio} & -- & 666 & 18,422 & 366 & 18,313 & 1.0 & 1.0 & 0.17 & 6.58 \\
& OmniCardio-Large & No & 683 & 2,960 & 61.3 & 3,082 & 5.97 & 5.94 & 0.16 & 1.19 \\
& OmniCardio-Large & Yes & 616 & 671 & 4.63 & 231 & 79.0 & 79.2 & 0.17 & 2.53 \\
\midrule
\multicolumn{11}{@{}l}{\textbf{c}\enspace Waveform fidelity and inference time on Cuffless BP (4 s)} \\
\midrule
Task & Method & \multicolumn{2}{c}{Sampling}
& Time (ms) $\downarrow$ & RMSE $\downarrow$ & Min RMSE $\downarrow$
& MAE $\downarrow$ & Min MAE $\downarrow$
& Pearson's $r$ $\uparrow$ & Max $r$ $\uparrow$ \\
\midrule

\multirow{6}{*}{\shortstack{PPG\\imputation}}
& UniCardio~\cite{chen2026unicardio} & \multicolumn{2}{c}{Single} & 122 & 0.1576 & 0.1115 & 0.1107 & 0.0827 & 0.9368 & 0.9660 \\
& UniCardio~\cite{chen2026unicardio} & \multicolumn{2}{c}{50-sample mean} & 6,100 & 0.1076 & 0.0837 & 0.0772 & 0.0629 & 0.9653 & 0.9799 \\
& OmniCardio-Small & \multicolumn{2}{c}{Greedy} & 1.77 & 0.1064 & 0.0766 & 0.0783 & 0.0585 & 0.9613 & 0.9787 \\
& OmniCardio-Small & \multicolumn{2}{c}{50-sample mean} & 88.9 & 0.0940 & 0.0698 & 0.0698 & 0.0539 & 0.9721 & 0.9854 \\
& OmniCardio-Medium & \multicolumn{2}{c}{Greedy} & 2.20 & 0.0905 & 0.0685 & 0.0668 & 0.0524 & 0.9699 & 0.9832 \\
& OmniCardio-Medium & \multicolumn{2}{c}{50-sample mean} & 110 & 0.0785 & 0.0615 & 0.0585 & 0.0474 & 0.9802 & 0.9888 \\
\midrule

\multirow{6}{*}{\shortstack{ECG\\imputation}}
& UniCardio~\cite{chen2026unicardio} & \multicolumn{2}{c}{Single} & 122 & 0.2489 & 0.1817 & 0.1160 & 0.0876 & 0.5792 & 0.7547 \\
& UniCardio~\cite{chen2026unicardio} & \multicolumn{2}{c}{50-sample mean} & 6,100 & 0.1713 & 0.1545 & 0.0828 & 0.0761 & 0.7705 & 0.8337 \\
& OmniCardio-Small & \multicolumn{2}{c}{Greedy} & 1.77 & 0.1625 & 0.0945 & 0.0751 & 0.0490 & 0.7711 & 0.9142 \\
& OmniCardio-Small & \multicolumn{2}{c}{50-sample mean} & 88.9 & 0.1403 & 0.1067 & 0.0673 & 0.0537 & 0.8205 & 0.9065 \\
& OmniCardio-Medium & \multicolumn{2}{c}{Greedy} & 2.20 & 0.1244 & 0.0825 & 0.0587 & 0.0433 & 0.8505 & 0.9346 \\
& OmniCardio-Medium & \multicolumn{2}{c}{50-sample mean} & 110 & 0.1078 & 0.0835 & 0.0521 & 0.0430 & 0.8820 & 0.9368 \\
\midrule

\multirow{6}{*}{\shortstack{PPG-to-ECG\\translation}}
& UniCardio~\cite{chen2026unicardio} & \multicolumn{2}{c}{Single} & 122 & 0.3670 & 0.2601 & 0.2545 & 0.2049 & 0.4060 & 0.7722 \\
& UniCardio~\cite{chen2026unicardio} & \multicolumn{2}{c}{50-sample mean} & 6,100 & 0.2726 & 0.2230 & 0.1931 & 0.1702 & 0.5943 & 0.8030 \\
& OmniCardio-Small & \multicolumn{2}{c}{Greedy} & 1.77 & 0.3061 & 0.2052 & 0.1994 & 0.1549 & 0.5294 & 0.8319 \\
& OmniCardio-Small & \multicolumn{2}{c}{50-sample mean} & 88.9 & 0.2579 & 0.2003 & 0.1763 & 0.1505 & 0.6216 & 0.8326 \\
& OmniCardio-Medium & \multicolumn{2}{c}{Greedy} & 2.20 & 0.2525 & 0.1534 & 0.1484 & 0.1071 & 0.6369 & 0.8841 \\
& OmniCardio-Medium & \multicolumn{2}{c}{50-sample mean} & 110 & 0.2160 & 0.1529 & 0.1317 & 0.1050 & 0.7092 & 0.8843 \\
\midrule

\multirow{6}{*}{\shortstack{PPG-to-ABP\\translation}}
& UniCardio~\cite{chen2026unicardio} & \multicolumn{2}{c}{Single} & 122 & 13.5971 & 11.9429 & 11.2591 & 10.2517 & 0.9156 & 0.9732 \\
& UniCardio~\cite{chen2026unicardio} & \multicolumn{2}{c}{50-sample mean} & 6,100 & 10.1092 & 8.9425 & 8.3707 & 7.6535 & 0.9500 & 0.9826 \\
& OmniCardio-Small & \multicolumn{2}{c}{Greedy} & 1.77 & 10.1754 & 8.7235 & 8.2622 & 7.3862 & 0.9416 & 0.9797 \\
& OmniCardio-Small & \multicolumn{2}{c}{50-sample mean} & 88.9 & 9.3655 & 8.1227 & 7.6854 & 6.9144 & 0.9525 & 0.9840 \\
& OmniCardio-Medium & \multicolumn{2}{c}{Greedy} & 2.20 & 7.7187 & 6.2578 & 6.0738 & 5.2061 & 0.9554 & 0.9838 \\
& OmniCardio-Medium & \multicolumn{2}{c}{50-sample mean} & 110 & 7.0010 & 5.7384 & 5.5767 & 4.7989 & 0.9652 & 0.9879 \\
\midrule
\multicolumn{11}{@{}l}{\textbf{d}\enspace Waveform fidelity and inference time on PulseDB (10 s)} \\
\midrule
Task & Method & \multicolumn{2}{c}{Sampling}
& Time (ms) $\downarrow$ & RMSE $\downarrow$ & Min RMSE $\downarrow$
& MAE $\downarrow$ & Min MAE $\downarrow$
& Pearson's $r$ $\uparrow$ & Max $r$ $\uparrow$ \\
\midrule

\multirow{3}{*}{\shortstack{PPG\\imputation}}
& UniCardio~\cite{chen2026unicardio} & \multicolumn{2}{c}{Single} & 366 & 0.6374 & 0.6006 & 0.4863 & 0.4539 & 0.2536 & 0.3473 \\
& OmniCardio-Large & \multicolumn{2}{c}{Greedy} & 4.63 & 0.1495 & 0.1235 & 0.1078 & 0.0901 & 0.8980 & 0.9252 \\
& OmniCardio-Large & \multicolumn{2}{c}{50-sample mean} & 231 & 0.1301 & 0.1123 & 0.0961 & 0.0844 & 0.9213 & 0.9385 \\
\midrule

\multirow{3}{*}{\shortstack{ECG\\imputation}}
& UniCardio~\cite{chen2026unicardio} & \multicolumn{2}{c}{Single} & 366 & 0.3727 & 0.3496 & 0.2420 & 0.2272 & 0.1042 & 0.2250 \\
& OmniCardio-Large & \multicolumn{2}{c}{Greedy} & 4.63 & 0.1790 & 0.1450 & 0.0896 & 0.0745 & 0.6654 & 0.7775 \\
& OmniCardio-Large & \multicolumn{2}{c}{50-sample mean} & 231 & 0.1521 & 0.1347 & 0.0791 & 0.0714 & 0.7235 & 0.7914 \\
\midrule

\multirow{3}{*}{\shortstack{PPG-to-ECG\\translation}}
& UniCardio~\cite{chen2026unicardio} & \multicolumn{2}{c}{Single} & 366 & 0.5270 & 0.4858 & 0.4302 & 0.4051 & 0.1491 & 0.3696 \\
& OmniCardio-Large & \multicolumn{2}{c}{Greedy} & 4.63 & 0.4736 & 0.4018 & 0.3945 & 0.3557 & 0.2213 & 0.6253 \\
& OmniCardio-Large & \multicolumn{2}{c}{50-sample mean} & 231 & 0.4281 & 0.3955 & 0.3721 & 0.3526 & 0.2756 & 0.5779 \\
\midrule

\multirow{3}{*}{\shortstack{PPG-to-ABP\\translation}}
& UniCardio~\cite{chen2026unicardio} & \multicolumn{2}{c}{Single} & 366 & 20.8091 & 19.4037 & 17.4689 & 16.5219 & 0.7826 & 0.8586 \\
& OmniCardio-Large & \multicolumn{2}{c}{Greedy} & 4.63 & 15.8331 & 14.1106 & 13.6994 & 12.6738 & 0.8919 & 0.9723 \\
& OmniCardio-Large & \multicolumn{2}{c}{50-sample mean} & 231 & 15.2131 & 13.6312 & 13.2293 & 12.2691 & 0.9008 & 0.9749 \\
\bottomrule
\end{tabular}%
}
\end{table*}

\end{appendices}

\end{document}